\documentclass[journal]{IEEEtran}
\ifCLASSINFOpdf
\else
\fi

\usepackage{graphicx} 

\usepackage{algorithm}
\usepackage{algorithmic}
\usepackage{tikz}
\usepackage{amsmath} 
\usepackage{bbding}
\usepackage{makecell}
\usepackage{xcolor}
\usepackage{xpatch}
\usepackage{colortbl}  
\usepackage{array} 
\usepackage{amssymb}
\usepackage{booktabs, multirow, tabularx}
\usepackage[colorlinks, citecolor=blue, linkcolor=red, urlcolor=magenta]{hyperref}

\definecolor{mygray}{gray}{.9}

\definecolor{clblue}{RGB}{222, 246, 246}
\newcommand{\cc}[1]{\cellcolor{clblue!70}{#1}}

\definecolor{cgray}{RGB}{191, 191, 191}

\definecolor{clblue}{RGB}{209, 246, 246}

\definecolor{clorange}{RGB}{255, 136, 16}

\definecolor{tabletitle}{gray}{.8}
\definecolor{ours}{gray}{.95}
\definecolor{ggray}{RGB}{127,127,127}

\definecolor{reda}{RGB}{202,0,0}

\definecolor{redb}{RGB}{217,148,143}

\definecolor{myyellow}{RGB}{190,144,0}
\definecolor{mygreen}{RGB}{0,136,51}
\definecolor{myblue}{RGB}{0,102,204}
\newcolumntype{B}{!{\vrule width 1pt}}
\usepackage{pifont}

\begin{document}

%
\title{Restoring Weather-Degraded and Compressed Images via DCT-Aligned Diffusion and Spectral Quantization}
%
%
%

\author{Wenxuan Fang, Chao Wang, Ziqi Gu, Jiangwei Weng, Junkai Fan, Jian Yang and Jun Li\textsuperscript{\rm *}

\thanks{This work was supported in part by the National Natural Science Foundation of China (NSFC) under Grant U24A20330, in part by the Basic Research Program of Jiangsu under Grant BK20263020, and in part by the Postgraduate Research \& Practice Innovation Program of Jiangsu Province under Grant 26CXJH1159.}
\thanks{Wenxuan Fang, Chao Wang, Ziqi Gu and Jiangwei Weng are with the School of Computer Science and Engineering, Nanjing University of Science and Technology, Nanjing, 210094, China (email: \{wenxuan\_fang, ziqigu, wengjiangwei\}@njust.edu.cn; wchao0601@163.com)}
\thanks{Jian Yang and Jun Li are with the School of Computer Science and Engineering, Nanjing University of Science and Technology, Nanjing 210094, China, and also with the School of Computer Science, Nanjing University, Nanjing 210023, China (e-mail:\{csjyang, junli\}@njust.edu.cn).}
\thanks{Junkai Fan is with School of Information and Engineering, Nanjing Xiaozhuang University, Nanjing, China (email: junkai.fan@njxzc.edu.cn)}
\thanks{Corresponding authors: Jun Li.}


}

\maketitle

\begin{abstract}
Adverse weather severely degrades image quality, and edge vision systems further compress imagery to meet bandwidth limits; reliably restoring heavily compressed \& weather-degraded images is therefore essential. Existing methods lack a unified treatment of weather-induced degradation and JPEG artifacts, limiting real-world applicability. To address this, we present DCT-Aligned Spectral Quantization Diffusion, termed \textbf{DCT-SQDiff}, a single-stage, Discrete Cosine Transform (DCT) aligned framework that jointly restores images under adverse visibility and low bitrates. Concretely, we propose a DCT Coefficient Adapter (DCA) that maps blockwise DCT coefficients into multi-band spectral priors and injects them as conditional modulation into the diffusion backbone, allowing band-aware, localized detail restoration exactly where content has been suppressed. To further counter compression-induced frequency-selective attenuation, we design a Differentiable 8$\times$8 Spectral Quantizer (SQ-8), which assigns a learnable positive gain to each DCT mode and acts as a soft, content-adaptive dequantizer that preconditions and compensates mid/high-frequency components. Extensive experiments and ablations across multiple compression levels and adverse weather types show that DCT-SQDiff achieves state-of-the-art performance in both distortion metrics and perceptual quality.
\end{abstract}

\begin{IEEEkeywords}
Image Restoration, discrete cosine transform, image compression.
\end{IEEEkeywords}

%
\IEEEpeerreviewmaketitle

\section{Introduction}
\label{sec:intro}

\IEEEPARstart{I}{n} many real-world systems (remote cameras, edge nodes, mobile platforms), sensor resolution keeps rising while the uplink is bandwidth-constrained and latency-bounded. Transmitting raw high-resolution images is impractical. In practice, the edge first applies lossy compression \cite{JPEG} (e.g., JPEG/H.264) and only then uploads the bitstream, after which the server-side attempts restoration and enhancement. Meanwhile, the imaging environment often suffers from adverse conditions (haze, low light), which, when coupled with quantization, further weaken low frequency textures, and ultimately degrade subjective quality and the robustness of downstream perception \cite{hu2025exploiting,wang2025msod,xu2026urnet,xu2026scaseg}.

\begin{figure*}[!t]
        \centering
        \includegraphics[width=0.97\linewidth]{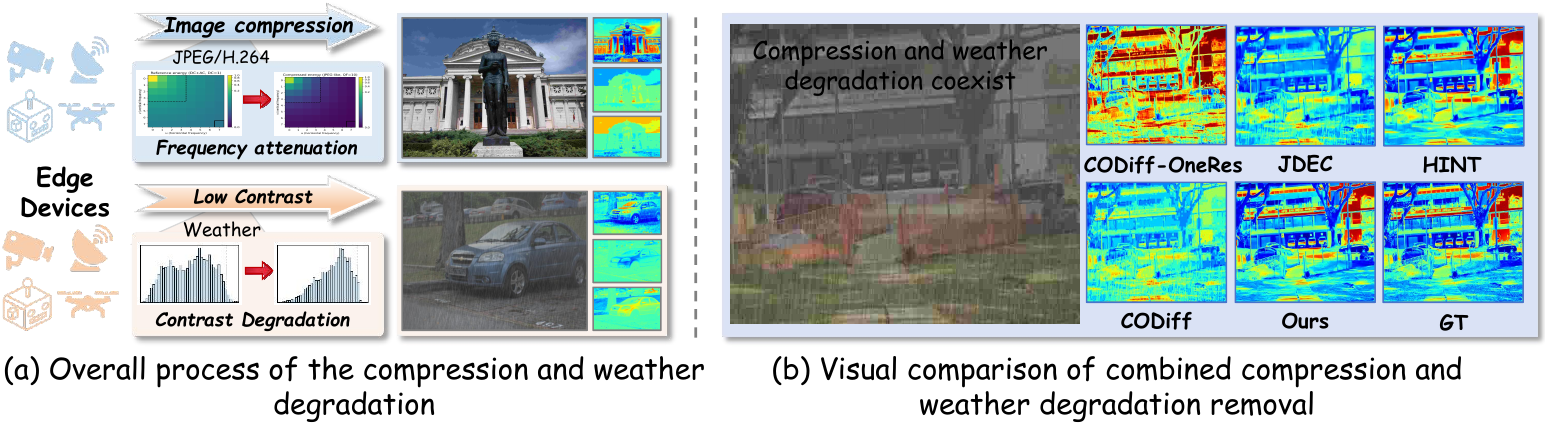}
        \vskip -0.1in 
        \caption{(a) Edge sensing scenario. Compression (JPEG/H.26x) attenuates mid/high-frequency detail, while adverse weather lowers luminance and contrast, producing a coupled distortion.  
        (b) Qualitative comparisons against compression restorers JDEC \cite{JDEC}/CODiff\cite{codiff}, a cascade compression weather pipeline CODiff-OneRes\cite{codiff, onerestore}, and a weather restorer HINT\cite{HINT} show that under jointly compressed and weather-degraded inputs, our method better recovers fine structures and restores global contrast.}
        \label{fig:motivation}
\end{figure*}

Classic adverse-weather image restoration (AWIR) methods~\cite{onerestore,trans-tur,fang2026weathercycle,HINT, zhang2025diff,an2025moe, yu2024multi} and JPEG artifact removal (JAR) models~\cite{codiff,JDEC,JPEG} have achieved strong performance in their respective regimes, yet they remain fundamentally limited when weather degradation and compression artifacts coexist. As illustrated in Fig.~\ref{fig:motivation}(a), adverse weather mainly suppresses global contrast and distorts low-frequency luminance structures, while lossy compression progressively removes mid/high-frequency details through block transform and quantization. These two degradations are not independent: weather first weakens the already fragile structural cues, and subsequent compression further discards the residual informative frequencies, resulting in a coupled distortion that is substantially more challenging than either task alone. In such cases, directly applying a weather restorer or a compression artifact remover in isolation cannot recover the missing information in a coordinated manner.

Existing solutions are therefore insufficient for this joint setting. A straightforward cascade of two experts, e.g., CODiff-OneRes~\cite{codiff,onerestore}, often accumulates errors across stages and still leaves visible haze residue, blocking, or over-smoothed textures under strong compression, as shown in Fig.~\ref{fig:motivation}(b). Pure compression restoration methods such as CODiff~\cite{codiff} and JDEC~\cite{JDEC} are mainly designed for clean yet compressed inputs; although they can suppress blocking and ringing artifacts, they cannot effectively recover the contrast loss and structural attenuation caused by adverse weather. Conversely, all-in-one weather restoration models such as HINT~\cite{HINT} exhibit some robustness to mixed degradations, but they operate purely in RGB space and do not explicitly account for the YCbCr representation, block transform, or frequency-selective quantization mechanism used in practical compression pipelines. As a result, they tend to recover global appearance while under-restoring mid/high-frequency details, or even over-smoothing textures that have already been weakened by compression.

The core difficulty lies in the mismatch between the degradation mechanism and the restoration space. Under the coexistence of weather degradation and compression, low-frequency luminance shifts induced by haze or low-light conditions are tightly entangled with compression-induced frequency-selective attenuation of mid/high-frequency components, making direct restoration in pixel space highly ill-posed. Prior studies~\cite{fang2026weathercycle,fang2025guided} have shown that adverse weather primarily perturbs the luminance channel, especially in terms of contrast and structural visibility, whereas practical image/video compression is performed in the YCbCr space through block transform and per-band quantization. This observation suggests that the coupled degradation is more naturally characterized in a compression-aligned spectral domain rather than in RGB pixels. We therefore adopt a DCT–aligned spectral representation: expressing signals in block–DCT coordinates embeds weather and compression in a unified spectral frame, enabling disentanglement and targeted, controllable restoration.

Motivated by the above, we propose DCT-Aligned Spectral Quantization Diffusion, named \textbf{DCT-SQDiff}, a single-stage, end-to-end restoration framework that is compression-aware in the DCT domain. The framework anchors to the compression-side representation while keeping the diffusion noise modeling unchanged, and introduces two complementary components. First, we present the DCT Coefficient Adapter (DCA), which maps block-wise DCT coefficients into a multi-band conditional prior and injects it into the diffusion backbone via lightweight modulation, enabling targeted detail compensation while maintaining conservative and stable responses on low-frequency and chroma components. Second, to effectively counter the compression-induced frequency-selective attenuation, we introduce a Differentiable $8\times8$ Spectral Quantizer (SQ-8). It assigns a learnable positive scaling to each DCT frequency, continuously emulating dequantization and serving as spectral preconditioning, thereby adaptively compensating mid/high-frequency components. Across multi-weather benchmarks and their JPEG-compressed variants, DCT-SQDiff improves both distortion metrics and perceptual quality, with the largest gains in the most realistic regime of low visibility and low bitrate. Our main contributions are summarized as follows:
\begin{itemize}
    \item We propose DCT-SQDiff, a single-stage end-to-end diffusion framework that formulates the joint restoration problem in a compression-aligned DCT domain. To the best of our knowledge, it is the first method specifically designed for real-world scenarios where adverse weather degradation and high-loss compression coexist.
    \item We design two key modules: the DCT Coefficient Adapter (DCA), which injects block-wise DCT responses as multi-band conditional guidance for band-aware, spatially targeted detail recovery without oversharpening low-frequency or chroma regions; and the differentiable 8$\times$8 Spectral Quantizer (SQ-8), which learns a positive gain per DCT mode and acts as a soft, content-adaptive dequantizer to compensate compression-induced mid/high-frequency attenuation across quality factors.  
    \item We demonstrate consistent gains over strong baselines on multi-weather benchmarks and their JPEG-compressed variants, improving both distortion and perceptual quality, especially under low visibility and low bitrate.
\end{itemize}

\section{Related Works}
\noindent\textbf{Adverse Weather Image Restoration.}
Adverse weather restoration aims to recover visibility and contrast under haze, low light, rain, and snow. Early methods typically target a single degradation type (dehazing \cite{fang2025guided}, low-light enhancement \cite{weng2024mamballie}, deraining \cite{dong2025channel}). More recent all-in-one models \cite{allinone, awrcp, diffbir, onerestore,  li2022all} attempt to handle multiple weather factors within a unified network. To improve generalization, prior work has advanced along three main directions: \textit{(i) architectural design}, including NAS-driven unified backbones \cite{allinone} and Transformer-based global context modeling\cite{transweather}; \textit{(ii) training strategy}, such as staged/contrastive regularization \cite{tklmr} to stabilize cross-condition transfer; and \textit{(iii) representation learning}, e.g., disentangling weather-invariant and weather-specific features \cite{wgwsnet}, injecting diffusion priors like DiffBIR \cite{diffbir, daclip, weatherdiff}, modeling likelihood in the latent space, and enriching attention \cite{HINT, MoCEIR} with global image statistics. While these approaches improve robustness across diverse weather, they typically assume that degradation is caused only by the environment. In practice, bandwidth-limited edge devices transmit compressed imagery, where block artifacts, band-limited texture, and contrast suppression co-occur.

\noindent\textbf{JPEG Artifact Removal.} Learning-based JPEG artifact reduction has progressed quickly. ARCNN~\cite{dong2015compression}, inspired by super-resolution~\cite{dong2014learning}, first cast compression removal as a deep restoration task. Later, Transformer-based models~\cite{zhang2019residual} leverage attention for long-range context, and GAN-based approaches~\cite{zheng2019implicit} emphasize perceptual realism. Dual-domain designs~\cite{JDEC,zheng2019implicit} process spatial pixels and DCT coefficients jointly, restoring fine detail while suppressing block artifacts. JPEG compression priors are increasingly exploited: quality ranking as auxiliary supervision~\cite{wang2021jpeg}, and quantization tables as explicit guidance for cross-QF adaptation~\cite{ehrlich2020quantization}. For blind settings, FBCNN~\cite{jiang2021towards} predicts a controllable QF-like parameter to trade off artifact removal and detail. PromptCIR~\cite{li2024promptcir} reframes restoration as a promptable task. Recent diffusion-based \cite{codiff} variants further inject JPEG-aware cues into powerful generative backbones, improving fidelity and perception under heavy compression.

\begin{figure*}[!t]
        \centering
        \includegraphics[width=0.96\linewidth]{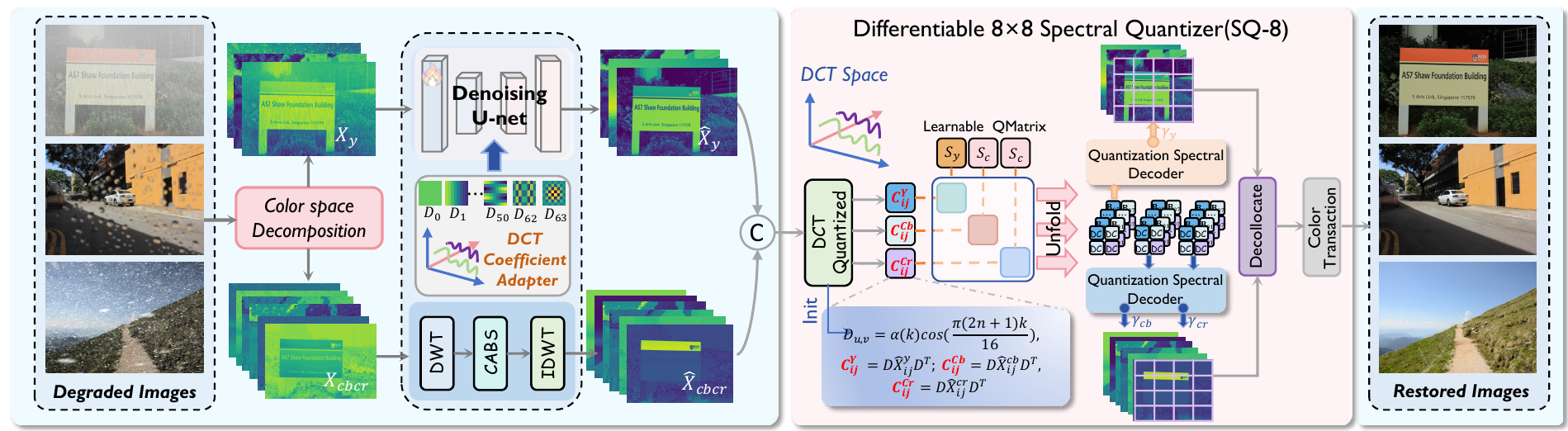}
        \vskip -0.1in 
        \caption{Overview of the proposed DCT-SQDiff. We decompose the degraded input into luma and chroma components and inject the DCT base into a denoising U-Net network via a DCT coefficient adapter (DCA) to achieve frequency-space oriented image restoration. The differentiable $8\times8$ Spectral Quantizer (SQ-8) applies learnable per-frequency gains and a spectral decoder to adaptively compensate quantized mid/high-frequency bands before reconstruction back to RGB, producing the restored image.}
        \label{fig:method}
\end{figure*}

\section{Methodology}
\noindent\textbf{Problem Formulation.} 
Let $x\in\mathbb{R}^{H\times W\times 3}$ denote the high-quality image and $y\in\mathbb{R}^{H\times W\times 3}$ the observation. Adverse conditions are modeled by an operator $\mathcal{W}(\cdot;\psi)$ with parameters $\psi$, producing a weather-degraded image:
\begin{equation}
x_w=\mathcal{W}(x;\psi).
\end{equation}

\noindent\textbf{Compression process.}
Starting from $x_w$, let $\Phi(\cdot)$ be the RGB$\to$YCbCr transform, so $(X_Y, X_{Cb}, X_{Cr})=\Phi(x_w)$. Let $N{=}8$ and partition the luminance and chroma images into non–overlapping blocks
$\mathbf{X}^{(c)}_{i,j}\in\mathbb{R}^{N\times N}$, $c\in\{Y,Cb,Cr\}$. 
The 2D–DCT of a block is written in the separable matrix form:
\begin{equation}
\begin{split}
    \mathbf{C}^{(c)}_{i,j}
&=
\mathbf{D}_N\,\mathbf{X}^{(c)}_{i,j}\,\mathbf{D}_N^{\!\top},
\\
\mathbf{D}_N(u,n)
&=
\gamma(u)\sqrt{\tfrac{2}{N}}
\cos\Big(\tfrac{\pi(2n{+}1)u}{2N}\Big),
\end{split}
\label{eq:dct}
\end{equation}
where $u,n\in\{0,\ldots,N{-}1\}$ and $\gamma(0){=}\tfrac{1}{\sqrt{2}}$, $\gamma(u){=}1$ for $u{>}0$ so that $\mathbf{D}_N$ is orthonormal. Quantization is performed element–wise with a predefined per–band step matrix
$\mathbf{Q}^{(c)}\in\mathbb{R}^{N\times N}$:
\begin{equation}
\mathbf{Z}^{(c)}_{i,j}
=
\mathrm{round}\big(\,\mathbf{C}^{(c)}_{i,j}\oslash \mathbf{Q}^{(c)}\,\big),
\label{eq:quant}
\end{equation}
where $\oslash$ denotes Hadamard division.
Larger entries of $\mathbf{Q}^{(c)}$~\cite{JPEG} imply stronger attenuation of the corresponding
frequencies (especially mid/high bands). 

\noindent\textbf{Coupled formation and implications.} We model a DCT compression at quality $\mathcal{C}_q$ as an operator.
The observation is generated by the composition:
\begin{equation}
y=\mathcal{C}_q\big(\,\mathcal{W}(x;\psi)\,\big).
\end{equation}

This composition unifies weather and compression in the single observation \(y\): the weather operator \(\mathcal{W}\) induces a low–frequency luminance/contrast shift (most salient in the \(Y\) channel), while the compression operator \(\mathcal{C}_q\) through blockwise DCT and per–band quantization \(\mathbf{Q}^{(c)}\), imposing frequency selective attenuation of mid/high bands and may introduce block discontinuities.

\subsection{Overall Architecture}

As shown in Fig.~\ref{fig:method}, our DCT-SQDiff performs joint restoration in a compression-aligned DCT space, where weather-induced low-frequency degradation and compression-induced frequency-selective attenuation of mid/high-frequency components become more explicitly decoupled and can be corrected in a targeted manner. The overall pipeline consists of three tightly coupled components: a DCT Coefficient Adapter (DCA) for frequency-aware conditioning, a lightweight branch for correct chromaticity bias, and a Differentiable 8$\times$8 Spectral Quantizer (SQ-8) for adaptive spectral compensation.

Given a degraded image, we first convert it into the YCbCr space and decompose it into the luminance $X_y$ and chroma $X_{cbcr}$. Since adverse weather mainly affects the luminance channel, $X_y$ is fed into a diffusion denoising U-Net to remove the low-frequency luminance shift. 
The chrominance channels primarily represent color variations and generally exhibit smoother spatial distributions. Therefore, applying diffusion-based modeling to the chroma channels would introduce additional computational overhead without directly addressing their primary restoration requirements. Instead, we employ DWT~\cite{chang2007direction} to decompose chroma features into frequency subbands, enabling efficient processing at reduced spatial resolution while retaining information for reconstruction through IDWT. Combined with CABS~\cite{zhang2018image}, this lightweight design facilitates chromaticity correction and color noise suppression while maintaining color consistency.

Specifically, the DCT Coefficient Adapter (DCA) extracts local spectral cues to guide the recovery of structures and textures weakened by weather degradation and quantization, while our SQ-8 replaces fixed dequantization with learnable per-frequency gains to compensate frequency-selective attenuation across different bitrates and image contents. Finally, blockwise IDCT and the inverse color transform are applied to reconstruct the restored RGB image with preserved spatial details.

\subsection{DCT Coefficient Adapter (DCA)}
To explicitly counter the weather component, we propose the DCT Coefficient Adapter (DCA), which transforms the degraded luminance  into a frequency-aware conditioning signal that (i) stabilizes the low-frequency luminance baseline, mitigating weather-induced contrast loss under a spatial reliability prior, and (ii) exposes attenuated bands and their spatial support for targeted detail recovery. 

\begin{figure}[!t]
        \centering
        \includegraphics[width=0.96\linewidth]{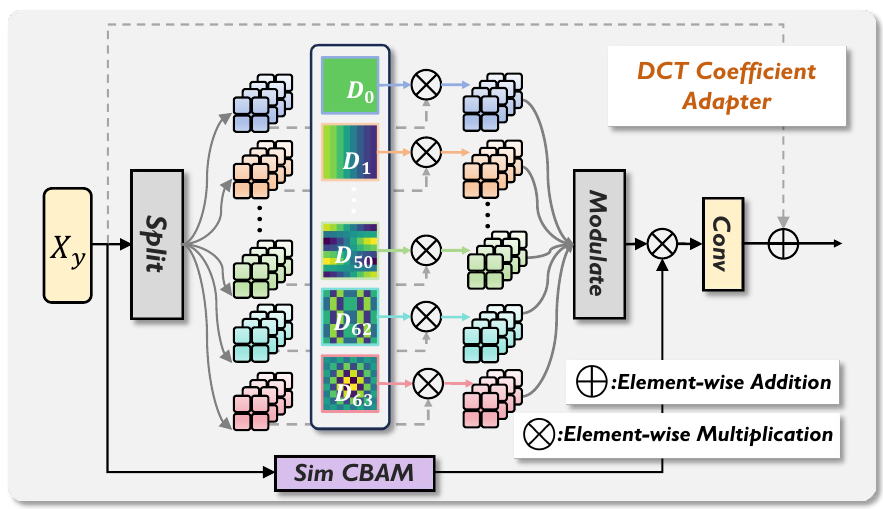}
        \vskip -0.1in 
        \caption{Overview of the proposed DCT Coefficient Adapter.}
        \label{fig:dca}
\end{figure}

As shown in Fig.~\ref{fig:dca}, we adopt the 2D discrete cosine transform as a selective filtering mechanism. Concretely, the luminance feature map $X_y$ is split along the channel axis into $n$ groups, $X_y = \big[\mathcal{X}^{y}_0,\ldots,\mathcal{X}^{y}_{n-1}\big], g\in\{0,\ldots,n{-}1\},$ each retaining the same spatial size while holding a $\tfrac{1}{n}$ share of channels. 
Let $D_8 \in \mathbb{R}^{8\times 8}$ be the orthonormal DCT matrix and $\mathbf{d}_k$ its $k$-th 1D basis. 
For a 2D frequency index $(i,j)$, the corresponding spatial kernel is $\mathbf{D}_{i,j}=\;\mathbf{d}_i\,\mathbf{d}_j^{\top}\in\mathbb{R}^{8\times 8}$. {The 8$\times$8 DCT defines 64 distinct 2D basis functions, corresponding to all frequency coordinates $(i,j)\in\{0,\ldots,7\}^2$. These bases are arranged in zigzag order, progressing from the DC component $(0,0)$ to the highest-frequency component $(7,7)$.} Then, we assign to each group $g$ a specific pair $(i_g,j_g)$, and filter that group with $\mathbf{D}_{i_g,j_g}$. 
Concatenating the band–filtered groups yields a spectrally selective representation:
\begin{equation}
\mathcal{U}
=
\big[
\mathcal{X}^{y}_0 * \mathbf{D}_{i_0,j_0},
\ldots,
\mathcal{X}^{y}_{n-1} * \mathbf{D}_{i_{n-1},j_{\,n-1}}
\big],
\label{eq:dct-group-concat-final}
\end{equation}
where $*$ denotes 2D convolution with the fixed DCT kernel. This ordering approximately arranges the 8×8 DCT bases from low to high spatial frequencies, allowing adjacent channel groups to capture progressively varying frequency components. Compared with arbitrary frequency assignments, zigzag grouping provides a structured frequency allocation that facilitates band-specific modulation and the joint modeling of coarse luminance structures and fine textures. Each group retains the same spatial resolution, while different groups extract complementary spectral responses.

Then, we introduce an adaptive spectral modulation mechanism that adjusts the extracted responses according to their coefficient magnitudes. Specifically, a spectral gate $\Gamma$ and a residual bias $\mathbf{B}$ are generated as:
\begin{equation}
\Gamma
=
\sigma\big(
\mathrm{C}_{3\times3}(|\mathcal{U}|)
\big),
\qquad
\mathbf{B}
=
\mathrm{C}_{1\times1}(\mathcal{U})
\end{equation}
where $\sigma(\cdot)$ denotes the sigmoid function, and $\mathrm{C}_{3\times3}$ and $\mathrm{C}_{1\times1}$ represent learnable convolutional operations. The modulated spectral representation is then obtained by:
\begin{equation}
\widehat{\mathcal{U}}
=
\Gamma\odot\mathcal{U}+\mathbf{B},
\end{equation}
where $\odot$ denotes element-wise multiplication. The magnitude-dependent gate adaptively regulates the contributions of different frequency responses, while the residual bias provides additional flexibility for compensating spectral variations caused by coupled degradations.

Although spectral modulation enhances frequency selectivity, directly applying the resulting responses may introduce undesirable corrections in spatially unreliable regions. To address this issue, we incorporate a lightweight spatial reliability mechanism based on SimCBAM. Specifically, the luminance features are used to estimate spatially varying attention weights, which regulate the modulated spectral representation:
\begin{equation}
\widetilde{\mathcal{U}}
=
\mathrm{SimCBAM}(X_y)
\otimes
\widehat{\mathcal{U}}
+
X_y,
\end{equation}
where $\otimes$ denotes the element-wise application of spatial attention weights. The resulting representation is subsequently transformed into a compact spectral prior through channel projection and spatial resizing:
\begin{equation}
\mathbf{P}
=
\Pi\big(\widetilde{\mathcal{U}}\big)
\in
\mathbb{R}^{d_b\times H_b\times W_b},
\label{eq:dca_prior}
\end{equation}
where $\Pi(\cdot)$ denotes the projection operation, and $H_b$ and $W_b$ are the spatial dimensions of the diffusion U-Net bottleneck features. Unlike multi-stage conditioning strategies, DCA employs a single spatial scale corresponding to the bottleneck resolution. The generated prior is injected only into the intermediate denoising blocks, without direct modulation of the encoder or decoder stages.

To integrate the spectral prior into the diffusion process, we adopt adaptive layer normalization (adaLN), which incorporates conditional information through feature-wise affine modulation. For an intermediate denoising block $\ell$ with feature representation
$\mathbf{z}_{\ell}\in
\mathbb{R}^{C_{\ell}\times H_b\times W_b}$,
the conditional transformation is formulated as:
\begin{equation}
\begin{aligned}
\mathbf{z}_{\ell+1}
=
\mathbf{z}_{\ell}
+
\mathcal{F}_{\ell}\Big(
&\mathrm{LN}(\mathbf{z}_{\ell})
\odot
\big(1+\gamma_{\ell}(\mathbf{P})\big)\\
&+
\beta_{\ell}(\mathbf{P})
\Big),
\end{aligned}
\label{eq:dca_adaln}
\end{equation}
where $\mathcal{F}_{\ell}(\cdot)$ denotes the transformation performed by the corresponding denoising block, and $\gamma_{\ell}(\cdot)$ and $\beta_{\ell}(\cdot)$ are lightweight $1\times1$ convolutional heads that map the spectral prior to channel-compatible modulation parameters.

\subsection{Differentiable $8{\times}8$ Spectral Quantizer (SQ-8)}
Traditional dequantization relies on fixed quantization tables and therefore often mismatches the actual link conditions or scene content. To better reflect real deployment, we propose \textbf{SQ-8}, which treats dequantization as a set of learnable, strictly positive per-band scalings in the DCT domain. SQ-8 directly models compression-induced frequency-selective attenuation from data, removing the need for any static table.

As illustrated in Fig.~\ref{fig:method}, let $\mathbf{\hat{X}}_Y,\mathbf{\hat{X}}_{Cb},\mathbf{\hat{X}}_{Cr}$ be the YCbCr components of the middle features $\hat{X}_m$. We divide each channel into $8{\times}8$ blocks and apply the orthonormal 2D–DCT with basis $D_8$:
\begin{equation}
\big\{\mathbf{X}^{(c)}_{ij}\big\}=\mathcal{P}_8(\mathbf{\hat{X}}_c),
\quad
\mathbf{C}^{(c)}_{ij}=D_8\,\mathbf{X}^{(c)}_{ij}D_8^{\!\top},\quad c\in\{Y,Cb,Cr\}.
\label{eq:sq8_dct}
\end{equation}

We replace fixed dequantization with positive, learnable band–gain matrices per component, introducing
\(S_y,S_c\!\in\!\mathbb{R}^{8\times8}\) with a stable parameterization
\(S_{\bullet}=\mathrm{softplus}(\Theta_{\bullet})+\varepsilon\) (\(\varepsilon\!>\!0\)),
and rescale block DCT coefficients element–wise:
\begin{equation}
    \widetilde{\mathbf{C}}^{(Y)}_{ij}=\mathbf{C}^{(Y)}_{ij}\odot S_y,\quad
\widetilde{\mathbf{C}}^{(CbCr)}_{ij}=\mathbf{C}^{(CbCr)}_{ij}\odot S_c,
\end{equation}
The softplus constraint ensures positivity and numerical stability, while learning from data allows \(S_y\) and \(S_c\) to absorb real attenuation patterns across bitrates and scenes.

Then we unfold every component into a 64-dimensional vector and place it on the block lattice, yielding 64-channel frequency stack
$X^{(c)}=\mathrm{unfold}_{64}\big(\widetilde{\mathbf{C}}^{(c)}\big)\in\mathbb{R}^{B\times 64\times 64}$. On this spectral grid, a lightweight quantization spectral decoder $\mathcal{F}^{(c)}_{\text{spec}}$ mixes information across the $64$ frequency channels and predicts a residual in the same units.  
Given the corresponding base stream $bX^{(c)}$, we compute:
\begin{equation}
\Delta X^{(c)} = \mathcal{F}^{(c)}_{\text{spec}}\big([X^{(c)} \| bX^{(c)}]\big), 
\quad
X^{(c)}_{\text{rec}} = bX^{(c)} + \gamma_i\Delta X^{(c)},
\end{equation}
with learnable gates $\gamma_y, \gamma_{cb}, \gamma_{cr}$ to stabilize the residual strength. Finally we decollocate the $64$ channels back to $8{\times}8$ blocks and apply inverse DCT:
\begin{equation}
\widehat{\mathbf{C}}^{(c)} = \mathrm{decollocate}_{64}\big(X^{(c)}_{\text{rec}}\big),\quad
\widehat{X}^{(c)} = \mathcal{T}^{-1}\big(\widehat{\mathbf{C}}^{(c)}\big),
\end{equation}
and the restored RGB image is obtained by the inverse color transform
$\widehat{x} = \Phi^{-1}\big(\widehat{X}^{Y},\ \widehat{X}^{Cb},\ \widehat{X}^{Cr}\big)$.

\subsection{Overall objective}
We train with three complementary losses pixel fidelity, DCT–spectral consistency, and diffusion noise regression with DCA conditioning:
\begin{equation}
\mathcal{L}
=\lambda_{\text{pix}}\,\mathcal{L}_{\text{pix}}
+\lambda_{\text{spec}}\,\mathcal{L}_{\text{DCT}}
+\lambda_{\text{diff}}\,\mathcal{L}_{\text{diff}},
\end{equation}
where $\lambda_{\text{pix}}$, $\lambda_{\text{spec}}$ and $\lambda_{\text{diff}}$ are hyperparameters and are set to 1.0, 0.3, and 0.8, respectively. 

\noindent\textbf{Pixel loss.}
Let $(X^{Y},X^{CbCr})=\Phi(x)$ and predicted $\widehat{x}=\Phi^{-1}(\widehat{X}^{Y},\widehat{X}^{CbCr})$.
We combine Y/CbCr fidelity with an RGB end-view term:
\begin{equation}
\mathcal{L}_{\text{pix}}
= \|\widehat{X}^{(c)}-X^{(c)}\|_{1} + \|\widehat{x}-x\|_{1}, c\in \{Y,Cb,Cr\}
\end{equation}

\noindent\textbf{DCT–spectral loss.}
Let $\mathcal{P}_8$ be $8{\times}8$ blocking, $\mathcal{T}$ the blockwise 2D–DCT. We enforce block–spectrum agreement as:
\begin{equation}
\mathcal{L}_{\text{DCT}}
=\sum_{c}\sum_{i,j}
\Big\|\big(\mathcal{T}(\mathcal{P}_8(\widehat{X}^{(c)})_{i,j})
-\mathcal{T}(\mathcal{P}_8(X^{(c)})_{i,j})\big)\Big\|_{1},
\end{equation}
explicitly restoring compression attenuated mid/high frequencies while mitigating block artifacts without over smoothing.

\noindent\textbf{Diffusion loss.}
We train an $\epsilon$-prediction denoiser on luminance with DCA conditioning:
\begin{align}
\mathcal{L}_{\text{diff}}
&= \mathbb{E}_{t,\epsilon}\,\big\|\epsilon - \epsilon_{\theta}\!\left(x_t^{Y},\, t,\, \mathbf{P}\right)\big\|_{2}^{2},
\end{align}
where $\mathbf{P}=\Psi_{\text{DCA}}(\Phi_{Y}(y))$ is the frequency-aware prior from the observed luminance.

\subsection{Implementation Details}

Our DCT-SQDiff is trained end-to-end using AdamW with $\beta_1=0.9$, $\beta_2=0.999$, and a weight decay of $1\times10^{-4}$. The initial learning rate is set to $2\times10^{-4}$ with cosine decay. Training is conducted on four RTX~A40 GPUs with a per-GPU batch size of 4. All training images are cropped to $256\times256$. Mixed-precision training and gradient clipping at 1.0 are employed for stable optimization.

The same optimization settings are maintained across the weather-only, joint weather–JPEG, and JPEG-only experiments, with separate models trained on their corresponding datasets. For H.264 evaluation, we directly use the model trained on JPEG-compressed images without additional fine-tuning. During inference, a fixed 2-step DDIM~\cite{song2020denoising} sampler is used for all diffusion-based restoration experiments.

\begin{table*}[!t]
    \centering
    \renewcommand{\arraystretch}{1.2}
       \caption{Multiple weather restoration comparisons, including image desnowing, deraining, deraining \& dehazing. The 1st and 2nd best results are emphasized with \textbf{\color{reda}red} and \textbf{\color{myblue}blue}, respectively.}
       \vskip -0.1in 
    \setlength{\tabcolsep}{5pt}
    \scalebox{0.96}{
    \begin{tabular}{p{0.25cm}|c|c|cc|cc|cc|cc|cc}
 \Xhline{1.2pt} 
        \multirow{2}{*}{\rotatebox[origin=c]{90}{Type}} & \multirow{2}{*}{Methods} 
          & \multirow{2}{*}{Venue} 
          & \multicolumn{2}{c|}{Snow100K-S} 
          & \multicolumn{2}{c|}{Snow100K-L}
          & \multicolumn{2}{c|}{RainDrop} 
          & \multicolumn{2}{c|}{Outdoor-Rain}
          & \multicolumn{2}{c}{\textbf{Average}} \\ 
        
          ~ & ~ & ~ & PSNR & SSIM & PSNR & SSIM & PSNR & SSIM & PSNR & SSIM & PSNR & SSIM  \\ \Xhline{0.9pt}

         \multirow{4}{*}{\rotatebox[origin=c]{90}{General}} & MPRNet \cite{mprnet} & CVPR'21  & 34.97 & 0.945  & 29.76 & 0.894 & - & - & 28.03 & 0.919 & - & - \\

        ~ & NAFNet \cite{nafnet} & ECCV'22  & 34.79 & 0.949  & 30.06 & 0.901 & 29.43 & 0.920 & 29.59 & 0.902  & 30.96 & 0.918\\

        ~ & Restormer \cite{restormer} & CVPR'22  & 35.03 & 0.948  & 30.28 & 0.912 & 30.91 & 0.915 & 30.21 & 0.920 & 31.60 & 0.923 \\ 

        ~ & FSNet \cite{fsnet} & PAMI'23  & 36.62 & \textbf{\color{myblue}0.961}  & 30.94 & 0.904 & 31.06 & 0.934 & 31.61 & 0.923 & 32.55 & 0.930 \\ \Xhline{0.9pt}  
        
         \multirow{12}{*}{\rotatebox[origin=c]{90}{All-in-one}} &  TransWeather \cite{transweather} & CVPR'22 & 32.51 & 0.934 & 29.31 &  0.887 & 30.17 &0.915 & 28.83 & 0.900 & 30.20 & 0.909\\

         ~ & TKL\&MR \cite{tklmr} & CVPR'22 & 34.80 & 0.948 & 30.24 & 0.902 & 30.99 & 0.927 & 29.92 & 0.916 & 31.48 & 0.923\\
        
         ~ & WGWS-Net \cite{wgwsnet} & CVPR'23 & 36.11 & 0.949 & 29.71 & 0.890 & 31.31 & 0.930 & 25.31 & 0.900 & 30.61 & 0.917\\

         ~ & $\text{WeatherDiff}_{64}$ \cite{weatherdiff}  & PAMI'23 & 35.83 & 0.956 & 30.09 & 0.904 & 30.71 & 0.931 & 29.64 & 0.931& 31.56 & 0.930\\

        ~ & PromptIR \cite{promptir} & NIPS'23  & 34.60 & 0.956  & 30.52 & 0.826 & 30.70 & 0.913 & 30.95 & 0.922  & 31.69 & 0.904\\ 
        
         ~ & AWRCP \cite{awrcp} & ICCV'23 & 36.92 & \textbf{\color{reda}0.965}  & 31.92  & \textbf{\color{myblue}0.934} & 31.93 & 0.931 & 31.39& 0.932& 33.04 & 0.940\\
         
        ~ & DA-CLIP \cite{daclip} & ICLR'24 & 32.65 & 0.869 & 30.02 &  0.762 & 29.03 &0.837 & 29.37& 0.870& 30.26 & 0.834 \\
        
        ~ & Histoformer \cite{Histoformer} & ECCV'24 & 37.41 & \textbf{\color{reda}0.965} & \textbf{\color{myblue}32.16} &  0.926 & \textbf{\color{myblue}33.06} & 0.944 & 32.08& 0.938& \textbf{\color{myblue}33.67} & 0.943 \\
         
         ~ & OneRestore \cite{onerestore}  & ECCV'24 & 36.80 & 0.956 & 31.46 & 0.906 & 31.77 &0.931 & 30.49& 0.932 & 32.63 & 0.931\\

        ~ & TransWeather-TUR \cite{trans-tur} & AAAI'25 & 34.14 & 0.937 & 30.32 & 0.892 & 31.61 & 0.933 & 29.75 & 0.907 & 30.67 & 0.907 \\

        ~ & MoCE-IR \cite{MoCEIR} & CVPR'25 & 35.66 & 0.957 & 30.49 & 0.913 & 30.92 & 0.917 & 30.04 & 0.906 & 31.78 & 0.923 \\ 

        ~ & HINT \cite{HINT} & ICCV'25 & \textbf{\color{myblue}37.43} & 0.960 & 32.09 & 0.933 & 31.96 & \textbf{\color{myblue}0.945} & \textbf{\color{myblue}32.26} & \textbf{\color{myblue}0.942} & 33.43 & \textbf{\color{myblue}0.945} \\ 
        
        ~ & EAMamba \cite{eamamba} & ICCV'25 & 34.17 & 0.943 & 28.98 & 0.881 & 29.22 & 0.898 & 28.72 & 0.891 & 30.27 & 0.903 \\
        
        \cline{2-13}
        
          ~ &  \textbf{DCT-SQDiff}(Ours)  & - & \textbf{\color{reda} 37.73} & \textbf{\color{reda}0.965} & \textbf{\color{reda} 32.55} & \textbf{\color{reda} 0.936}
          &\textbf{\color{reda}33.28} & \textbf{\color{reda} 0.951} & \textbf{\color{reda} 34.63} & \textbf{\color{reda} 0.948}   & \textbf{\color{reda} 34.45}& \textbf{\color{reda} 0.950} \\  \Xhline{1.2pt} 

    \end{tabular}
  }
    \label{table:all_weather_result}
\end{table*}

\begin{figure*}[!t]
        \centering
        \includegraphics[width=0.96\linewidth]{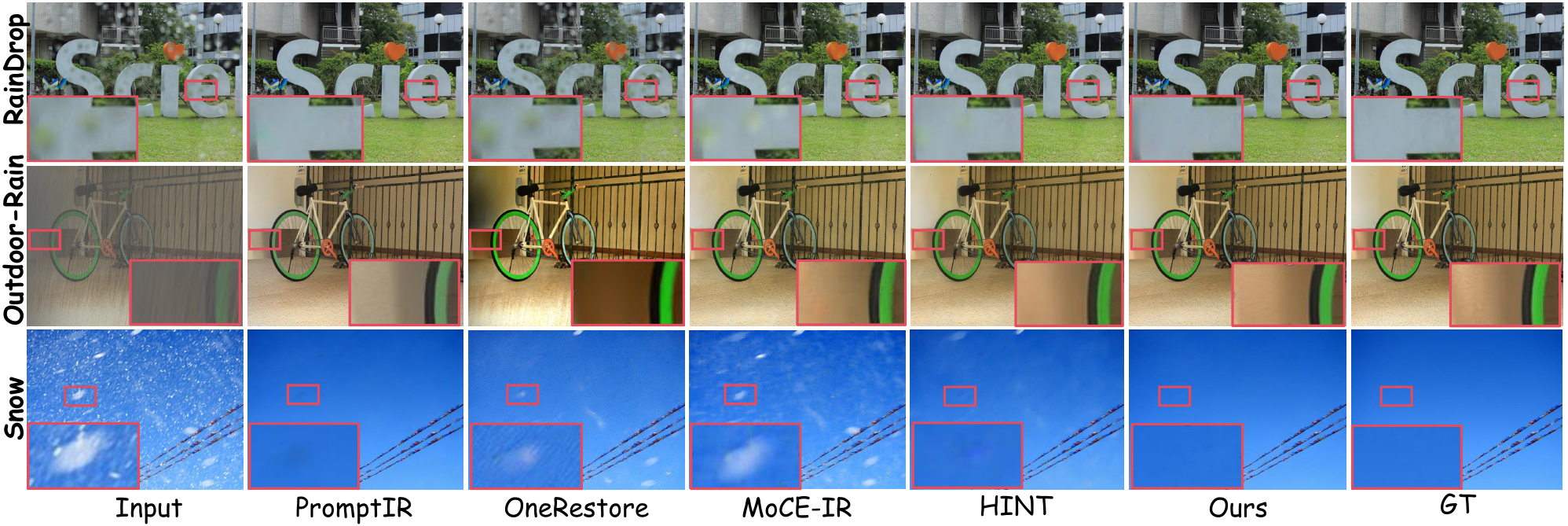}
        \vskip -0.1in 
        \caption{Qualitative comparison on AllWeather dataset (RainDrop / Outdoor-Rain / Snow). Please zoom in for a better view.}
        \label{fig:allweather_results}
\end{figure*}

\begin{table*}[!t]
    \centering
    
       \caption{Comparison to state-of-the-art on composited degradations in the CDD11 dataset.}
       \vskip -0.1in 
    \setlength{\tabcolsep}{2pt}
    \renewcommand{\arraystretch}{1.2}
    \scalebox{0.85}{
    \begin{tabular}{c|c|cc|cc|cc|cc|cc|cc|cc|cc|cc|cc|cc|cc}
 \Xhline{1.2pt} 
         \multirow{2}{*}{Methods} 
          & \multirow{2}{*}{Venue} 
          & \multicolumn{8}{c|}{\textit{CDD11-Single}} 
          & \multicolumn{10}{c|}{\textit{CDD11-Double}}
          & \multicolumn{4}{c|}{\textit{CDD11-Triple}} 
          & \multicolumn{2}{c}{\multirow{2}{*}{Avg}} \\ 
          
       \cline{3-24}
         
           ~ & ~ & \multicolumn{2}{c}{Low(L)}   & \multicolumn{2}{c}{Haze(H)}  &\multicolumn{2}{c}{Rain(R)}  & \multicolumn{2}{c|}{Snow(S)}  &\multicolumn{2}{c}{L+H}  & \multicolumn{2}{c}{L+R}  & \multicolumn{2}{c}{L+S} & \multicolumn{2}{c}{H+R}  & \multicolumn{2}{c|}{H+S}  & \multicolumn{2}{c}{L+H+R}  &  \multicolumn{2}{c|}{L+H+S} &  \\ 
           \hline \hline 
          AirNet  &  CVPR'22 & 
         24.83 &\cc{.778} & 
         24.21 &\cc{.951} & 
         26.55&\cc{.891} & 
         26.79&\cc{.919}
        & 23.23&\cc{.779} & 
        22.82&\cc{.710} & 
        23.29&\cc{.723} & 
        22.21&\cc{.868} & 
        23.29&\cc{.901}
        & 21.80&\cc{.708} & 
        22.24&\cc{.725} & 
        23.75&\cc{.814}\\

         PromptIR  & NIPS'23 & 
        26.32&\cc{.805} & 
        26.10&\cc{.969} & 
        31.56&\cc{.946} & 
        31.53&\cc{.960} & 
        24.49 &\cc{.789} & 
        25.05&\cc{.771} & 
        24.51&\cc{.761} & 
        24.54&\cc{.924} & 
        23.70&\cc{.925} & 
        23.74&\cc{.752} & 
        23.33&\cc{.747} & 
        25.90&\cc{.850}\\

         WGWS-Net   & CVPR'23 & 
        24.39&\cc{.774} & 
        27.90&\cc{.982} & 
        33.15&\cc{.964} & 
        34.43&\cc{.973} & 
        24.27&\cc{.800} & 
        25.06&\cc{.772} & 
        24.60&\cc{.765} & 
        27.23&\cc{.955} & 
        27.65&\cc{.960} & 
        23.90&\cc{.772} & 
        23.97&\cc{.771} & 
        26.96&\cc{.863} \\ 

         WeatherDiff  & PAMI'23 & 
        23.58&\cc{.763} & 
        21.99&\cc{.904} & 
        24.85&\cc{.885} & 
        24.80&\cc{.888} & 
        21.83&\cc{.756} & 
        22.69&\cc{.730} & 
        22.12&\cc{.707} & 
        21.25&\cc{.868} & 
        21.99&\cc{.868} & 
        21.23&\cc{.716} & 
        21.04&\cc{.698} & 
        22.49&\cc{.799} \\ 

        OneRestore  & ECCV'24 & 
       26.48 &\cc{\textbf{\color{reda}.826}} & 
       32.52&\cc{\textbf{\color{myblue}.990}} & 
       33.40&\cc{.964}& 
       34.31&\cc{.973} & 
       25.79&\cc{\textbf{\color{reda}.822}} &
       25.58&\cc{\textbf{\color{myblue}.799}} & 
       25.19&\cc{.789} & 
       \textbf{\color{myblue}29.99}&\cc{.957} & 
       \textbf{\color{reda}30.21}&\cc{\textbf{\color{myblue}.964}} & 
       24.78&\cc{.788} & 
       24.90&\cc{\textbf{\color{myblue}.791}} & 
       28.47&\cc{.878} \\

        DPPD & TIP’25 & 
        27.22 & \cc{.820} &
        31.08 & \cc{.988} &
        34.53 & \cc{\textbf{\color{myblue}.968}} &
        35.48 & \cc{.978} & 
        \textbf{\color{myblue}26.29} & \cc{.812} &
        \textbf{\color{reda}26.36} & \cc{.796} & 
        \textbf{\color{myblue}26.11} & \cc{.789} &
        29.87 & \cc{.958} & 
        29.64 & \cc{.963} & 
        25.30 & \cc{.782} & 
        25.37 & \cc{.781} &
        28.84 & \cc{.875} \\
        
        MoCE-IR & CVPR'25 & 
        27.26 & \cc{\textbf{\color{myblue}.824}} & 
        \textbf{\color{myblue}32.66} & \cc{\textbf{\color{myblue}.990}} & 
        34.31& \cc{\textbf{\color{reda}.970}} & 
        \textbf{\color{myblue}35.91} & \cc{\textbf{\color{myblue}.980}} & 
        26.24& \cc{.817} &
        26.25 & \cc{\textbf{\color{reda}.800}} &
        26.04 & \cc{\textbf{\color{myblue}.793}} & 
        29.93&\cc{\textbf{\color{myblue}.964}} & 
        30.19 &\cc{\textbf{\color{reda}.970}}& 
        \textbf{\color{myblue}25.41}&\cc{\textbf{\color{myblue}.789}} &
        \textbf{\color{myblue}25.39}&\cc{.790} & 
        \textbf{\color{myblue}29.05}&\cc{\textbf{\color{myblue}.881}}
            \\

        HINT & ICCV'25 & 
        \textbf{\color{myblue}27.65} & \cc{.822} & 
        29.51 & \cc{.979} & 
        \textbf{\color{myblue}34.65}& \cc{.961} & 
        34.65 & \cc{.971} & 
        25.19& \cc{.819} &
        25.66 & \cc{.795} &
        25.18 & \cc{.788} & 
        28.66&\cc{.959} & 
        28.81 &\cc{.958}& 
        24.50&\cc{\textbf{\color{myblue}.789}} &
        24.67&\cc{.788} & 
        28.10 &\cc{.875}
            \\

        EAMamba & ICCV'25 & 
        26.75 & \cc{.800} & 
        27.48 & \cc{.974} & 
        32.91& \cc{.955} & 
        25.46 & \cc{.767} & 
        24.91& \cc{.783} &
        25.65 & \cc{.796} &
        25.46 & \cc{.771} & 
        26.46& \cc{.936} & 
        26.23 &\cc{.946}& 
        24.15&\cc{.760} &
        24.16&\cc{.762} & 
        26.33&\cc{.841}
            \\
        \hline  \hline 
        
       \textbf{DCT-SQDiff} (Ours)  & - & 
       \textbf{\color{reda}27.68} & \cc{\textbf{\color{reda}.826}} & 
       
      \textbf{\color{reda}32.79} & \cc{\textbf{\color{reda}.991}} & 
      
      \textbf{\color{reda}34.79} & \cc{\textbf{\color{reda}.970}} & 
      
      \textbf{\color{reda}35.93} & \cc{\textbf{\color{reda}.981}} & 
      
      \textbf{\color{reda}26.33}& \cc{\textbf{\color{myblue}.820}} & 
      
       \textbf{\color{myblue}26.33} &  \cc{.798} &  
      \textbf{\color{reda}26.31} & \cc{\textbf{\color{reda}.799}} & 
      
      \textbf{\color{reda}30.65} & \cc{\textbf{\color{reda}.965}} & 
      
      \textbf{\color{myblue}30.20} & \cc{\textbf{\color{reda}.970}} &
      
      \textbf{\color{reda}25.44} & \cc{\textbf{\color{reda}.790}} &
      
      \textbf{\color{reda}25.55} &  \cc{\textbf{\color{reda}.807}} & 
      
      \textbf{\color{reda}29.27} & \cc{\textbf{\color{reda}.883}}\\  \Xhline{1.2pt} 
    \end{tabular}
  } 
    \label{table:cdd_results}
\end{table*}

\begin{table*}[t]
\scriptsize
 \caption{Quantitative comparison of weather degradation and compression coupling.}
 \label{tab:jpeg}
 \vskip -0.1in 
  \setlength{\tabcolsep}{2pt}
 \renewcommand{\arraystretch}{1.1}
\centering
\scalebox{0.87}{
\begin{tabular}{l|c|cccc|cccc|cccc|cccc|cccc}
\toprule[0.15em]

 \multirow{3}{*}{Methods} & \multirow{3}{*}{QF} & \multicolumn{4}{c|}{OneRestore \cite{onerestore} (ECCV'24)}  & \multicolumn{4}{c|}{CODiff-OneRes \cite{codiff}\cite{onerestore}}  & \multicolumn{4}{c|}{HINT \cite{HINT} (ICCV'25)} & \multicolumn{4}{c|}{CODiff \cite{codiff} (ICCV'25)} & \multicolumn{4}{c}{\textbf{DCT-SQDiff} (Ours)} \\

 & ~ & LPIPS$\downarrow$ & PSNR$\uparrow$ & SSIM$\uparrow$ & MUSIQ$\uparrow$ & LPIPS$\downarrow$ & PSNR$\uparrow$ & SSIM$\uparrow$ & MUSIQ$\uparrow$ & LPIPS$\downarrow$ & PSNR$\uparrow$ & SSIM$\uparrow$ & MUSIQ$\uparrow$ & LPIPS$\downarrow$ & PSNR$\uparrow$ & SSIM$\uparrow$ & MUSIQ$\uparrow$ & LPIPS$\downarrow$ & PSNR$\uparrow$ & SSIM$\uparrow$ & MUSIQ$\uparrow$ \\

\midrule[0.15em]
\multirow{3}{*}{Allweather} & 10 
    & 0.6025 & 18.548 & 0.5235 & 37.717 
    & 0.5001 & 18.673 & 0.5532 & 45.072 
    & 0.4939 & \textbf{\color{myblue}21.856} & \textbf{\color{myblue}0.6400} & 48.836 
    & \textbf{\color{myblue}0.4269} & 17.885 & 0.5374 & \textbf{\color{myblue}53.089}
    & \textbf{\color{reda}0.3319} & \textbf{\color{reda}24.456} & \textbf{\color{reda}0.6842} & \textbf{\color{reda}59.163} \\

 & 20  
     & 0.4964 & 19.972 & 0.5685 & 50.044 
     & 0.4563 & 19.336 & 0.6155 & 51.844 
     & \textbf{\color{myblue}0.3718} & \textbf{\color{myblue}23.653} & \textbf{\color{myblue}0.6826} & \textbf{\color{myblue}56.757} 
     & 0.4016& 18.002 & 0.5569 & 56.539
     & \textbf{\color{reda}0.3264} & \textbf{\color{reda}25.440} & \textbf{\color{reda}0.7361} & \textbf{\color{reda}60.790} \\

 & 30 
     & 0.4434 & 20.109 & 0.6523 & 53.135
     & 0.3918 & 20.398 & 0.6314 & 54.477 
     & \textbf{\color{myblue}0.3611} & \textbf{\color{myblue}25.056} & \textbf{\color{myblue}0.7094} & \textbf{\color{myblue}58.837} 
     & 0.3949 & 18.216 & 0.5689 & 58.249
     & \textbf{\color{reda}0.3007} & \textbf{\color{reda}26.846} & \textbf{\color{reda}0.7923} & \textbf{\color{reda}62.611} \\ \midrule

\multirow{3}{*}{CDD11} & 10 
    & 0.5679 & 16.674 & 0.4291 & 45.419 
    & 0.5621 & \textbf{\color{myblue}20.609} & 0.4539 & 50.180 
    & 0.5967 & 19.920 & \textbf{\color{myblue}0.4946} & 49.988
    & \textbf{\color{myblue}0.4635} & 15.471 & 0.4636 & \textbf{\color{myblue}52.840}
    & \textbf{\color{reda}0.3652} & \textbf{\color{reda}23.370} & \textbf{\color{reda}0.6721} & \textbf{\color{reda}59.176}  \\

& 20  
    & 0.5301 & 17.693 & 0.4417 & 47.189 
    & 0.5049 & \textbf{\color{myblue}22.641} & 0.4631 & 51.364 
    & \textbf{\color{myblue}0.4362} & 20.064 & \textbf{\color{myblue}0.5067} & 50.114 
    & 0.4517 & 16.436 & 0.5022 & \textbf{\color{myblue}57.561}
    & \textbf{\color{reda}0.3329} & \textbf{\color{reda}24.160} & \textbf{\color{reda}0.6913} & \textbf{\color{reda}60.491} \\

 & 30 
     & 0.4939 & 19.005 & 0.4599 & 50.943 
     & 0.4764 & \textbf{\color{myblue}22.971} & 0.4733 & 52.671 
     & \textbf{\color{myblue}0.4269} & 22.643 & \textbf{\color{myblue}0.5665} & 53.210  
     & 0.4313 & 16.988 & 0.5321 & \textbf{\color{myblue}59.115}
     & \textbf{\color{reda}0.3213} & \textbf{\color{reda}25.415} & \textbf{\color{reda}0.7065} & \textbf{\color{reda}63.314}\\

\bottomrule[0.15em]
\end{tabular} }
\end{table*}

\begin{figure*}[!t]
        \centering
        \includegraphics[width=0.96\linewidth]{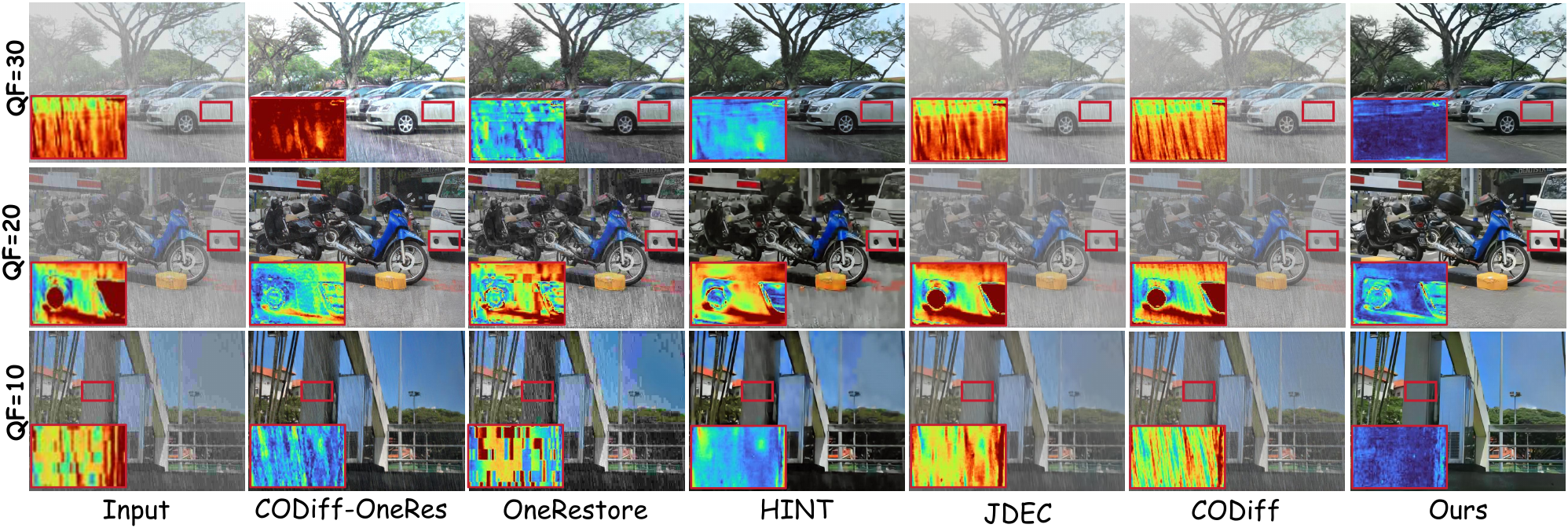}
        \vskip -0.1in 
        \caption{Visual comparison of weather degradation and compression for different quality factors (QF=10, 20, and 30). The small red box is the residual image; the lighter the color, the smaller the difference with the GT.}
        \label{fig:allweather_jpeg_results}
\end{figure*}

\section{Experiments}

\noindent\textbf{Benchmarks and settings.}
We evaluate our method under four experimental regimes.
(1) \textbf{Weather-only restoration}. We use the AllWeather~\cite{allinone} benchmark, which contains four adverse-weather subsets including Snow100K-S, Snow100K-L, RainDrop, and Outdoor-Rain, as well as the CDD11~\cite{onerestore} benchmark covering 11 composite degradation settings.
(2) \textbf{Coupled weather-compression restoration}. To simulate bandwidth-constrained edge transmission, we further JPEG-compress the weather-degraded images in AllWeather and CDD11 with quality factors (QF) in $\{10,20,30\}$, resulting in paired inputs corrupted by both adverse weather and compression artifacts.
(3) \textbf{JPEG-only restoration}. To verify that the proposed framework is not limited to weather-aware recovery, we additionally evaluate on two standard JPEG artifact removal benchmarks, LIVE-1 and DIV2K-val, with QF=$10/20/30$.
(4) \textbf{Video H.264 compression}. Beyond JPEG, we further assess robustness on an H.264/AVC compression pipeline, where the weather-degraded images are encoded with quantization parameters QP of 30 and 40. In this setting, we directly test the model trained under the JPEG-based joint restoration setup, without extra fine-tuning.
To ensure a fair comparison, all comparison methods were retrained or used with official weights to obtain optimal performance. 

\noindent\textbf{Baselines and metrics.}
For the weather restoration task, we evaluate PSNR and SSIM on images to measure pixel-level fidelity and structural consistency. For the coupled weather–compression scenario, we additionally employ LPIPS \cite{lpips}, DISTS, M-IAQ~\cite{ma2016group} and MUSIQ \cite{ke2021musiq} to assess perceptual quality and aesthetic realism, alongside PSNR and SSIM for quantitative fidelity.

\subsection{Quantitative comparison}

\noindent\textbf{Weather-only restoration.}
As shown in Tab.~\ref{table:all_weather_result}, DCT-SQDiff achieves the best overall performance across multiple adverse weather conditions, consistently outperforming both general-purpose and all-in-one restoration methods. Compared with the strongest competitor HINT~\cite{HINT}, our method improves the average PSNR by about 3\% and the average SSIM by about 0.5\%. The advantage is particularly evident on challenging hybrid degradations such as Outdoor-Rain. In this case, DCT-SQDiff yields nearly 7\% higher restoration fidelity. 

Tab.~\ref{table:cdd_results} further reports the results on the more complex CDD11 benchmark. Across single, double, and triple degradation settings, DCT-SQDiff achieves the best average performance and surpasses recent strong competitors, including the MoE-based MoCE-IR~\cite{MoCEIR} and the Mamba-based EAMamba~\cite{eamamba}. In particular, compared with recent sota methods such as MoCE-IR~\cite{MoCEIR} and HINT~\cite{HINT}, our model obtains about 3\% higher average PSNR and around 1\% higher SSIM. Under more challenging compound cases, such as L+H+R and L+H+S, the proposed method maintains a clear advantage, verifying its ability to jointly recover global illumination and fine-scale textures under mixed degradation patterns.

\noindent\textbf{Joint weather-compression restoration.}
As shown in Tab.~\ref{tab:jpeg}, DCT-SQDiff consistently outperforms OneRestore~\cite{onerestore}, HINT~\cite{HINT}, CODiff~\cite{codiff}, and the cascade CODiff-OneRes across AllWeather and CDD11 at QF$=10/20/30$. On AllWeather at QF$=10$, our method improves PSNR by 2.60 dB over HINT, reduces LPIPS by 22\% compared with CODiff, and increases MUSIQ by 3.1. On CDD11, it further reduces LPIPS by 21\% relative to CODiff. These improvements demonstrate its effectiveness in jointly recovering weather-degraded structures and suppressing compression artifacts, overcoming the limitations of single-task and cascaded restoration methods.

\begin{table*}[t]
\scriptsize
 \caption{Quantitative comparison on the LIVE-1 and DIV2K-val datasets.}
 \label{tab:live1}
 \vskip -0.1in 
 \setlength{\tabcolsep}{2pt}
 \renewcommand{\arraystretch}{1.2}
\centering
\scalebox{0.9}{
\begin{tabular}{l|c|cccc|cccc|cccc|cccc}
\toprule[0.15em]

 \multirow{3}{*}{Methods} & \multirow{3}{*}{QF} & \multicolumn{4}{c|}{JPEG}  & \multicolumn{4}{c|}{JDEC}  & \multicolumn{4}{c|}{CODiff} & \multicolumn{4}{c}{Ours}  \\ 

 & ~ & LPIPS$\downarrow$ & DISTS$\downarrow$ & MUSIQ$\uparrow$ & M-IAQ$\uparrow$ 
 & LPIPS$\downarrow$ & DISTS$\downarrow$ & MUSIQ$\uparrow$ & M-IAQ$\uparrow$  
 & LPIPS$\downarrow$ & DISTS$\downarrow$ & MUSIQ$\uparrow$ & M-IAQ$\uparrow$  
 & LPIPS$\downarrow$ & DISTS$\downarrow$ & MUSIQ$\uparrow$ & M-IAQ$\uparrow$   \\

\midrule[0.15em]
\multirow{3}{*}{LIVE-1} & 10 
    & 0.3013 & 0.2384 & 53.88 & 0.3509
    & 0.2450 & 0.1740 & 70.80 & 0.4065 
    & \textbf{\color{reda}{0.1428}} & \textbf{\color{reda}{0.0867}} & \textbf{\color{reda}{74.39}} & \textbf{\color{myblue}{0.5438}}
    & \textbf{\color{myblue}{0.1549}} & \textbf{\color{myblue}{0.1165}} & \textbf{\color{myblue}{72.36}} & \textbf{\color{reda}{0.7164}} \\

 & 20  
     & 0.1799 & 0.1653 & 64.12 & 0.4411 
     & 0.1555 & 0.1282 & 73.81 & 0.4433 
     & \textbf{\color{reda}{0.1101}} & \textbf{\color{reda}{0.0682}} & \textbf{\color{reda}{74.34}} & \textbf{\color{myblue}{0.5323}}
     & \textbf{\color{myblue}{0.1165}} & \textbf{\color{myblue}{0.0856}} & \textbf{\color{myblue}{74.13}} & \textbf{\color{reda}{0.5432}} \\

 & 30 
     & 0.1351 & 0.1462 & 68.03 & 0.4760 
     & 0.1432 & 0.1094 & 74.64 & 0.4621 
     & \textbf{\color{reda}{0.1032}} & \textbf{\color{reda}{0.0601}} & \textbf{\color{reda}{75.21}} & \textbf{\color{myblue}{0.5632}}
     & \textbf{\color{myblue}{0.1060}} & \textbf{\color{myblue}{0.0611}} & \textbf{\color{myblue}{75.16}} & \textbf{\color{reda}{0.5703}} \\ 
\midrule

\multirow{3}{*}{DIV2K-val} & 10 
    & 0.3234 & 0.2255 & 47.53 & 0.3120 
    & 0.2313 & 0.1581 & \textbf{\color{reda}{67.48}} & 0.3689
    & \textbf{\color{myblue}{0.1436}} & \textbf{\color{reda}{0.0714}} & \textbf{\color{myblue}{66.97}} & \textbf{\color{myblue}{0.4113}}
    & \textbf{\color{reda}{0.1406}} & \textbf{\color{myblue}{0.0901}} & 66.41 & \textbf{\color{reda}{0.4132}}  \\

& 20  
    & 0.2072 & 0.1465 & 57.45 & 0.3557 
    & 0.1565 & 0.1152 & \textbf{\color{reda}{69.90}} & 0.3927 
    & \textbf{\color{reda}{0.1020}} & \textbf{\color{reda}{0.0511}} & 66.66 & \textbf{\color{myblue}{0.4042}}
    & \textbf{\color{myblue}{0.1209}} & \textbf{\color{myblue}{0.0521}} & \textbf{\color{myblue}{67.62}} & \textbf{\color{reda}{0.4123}} \\

 & 30 
     & 0.1861 & 0.1364 & 59.67 & 0.3660
     & 0.1432 & 0.1063 & \textbf{\color{reda}{70.06}} & 0.4031  
     & \textbf{\color{reda}{0.1170}} & \textbf{\color{reda}{0.0510}} & 67.09 & \textbf{\color{myblue}{0.4122}}
     & \textbf{\color{myblue}{0.1176}} & \textbf{\color{myblue}{0.0522}} & \textbf{\color{myblue}{67.76}} & \textbf{\color{reda}{0.4160}}\\

\bottomrule[0.15em]
\end{tabular}}
\end{table*}

\begin{figure*}[!t]
        \centering
        \includegraphics[width=0.96\linewidth]{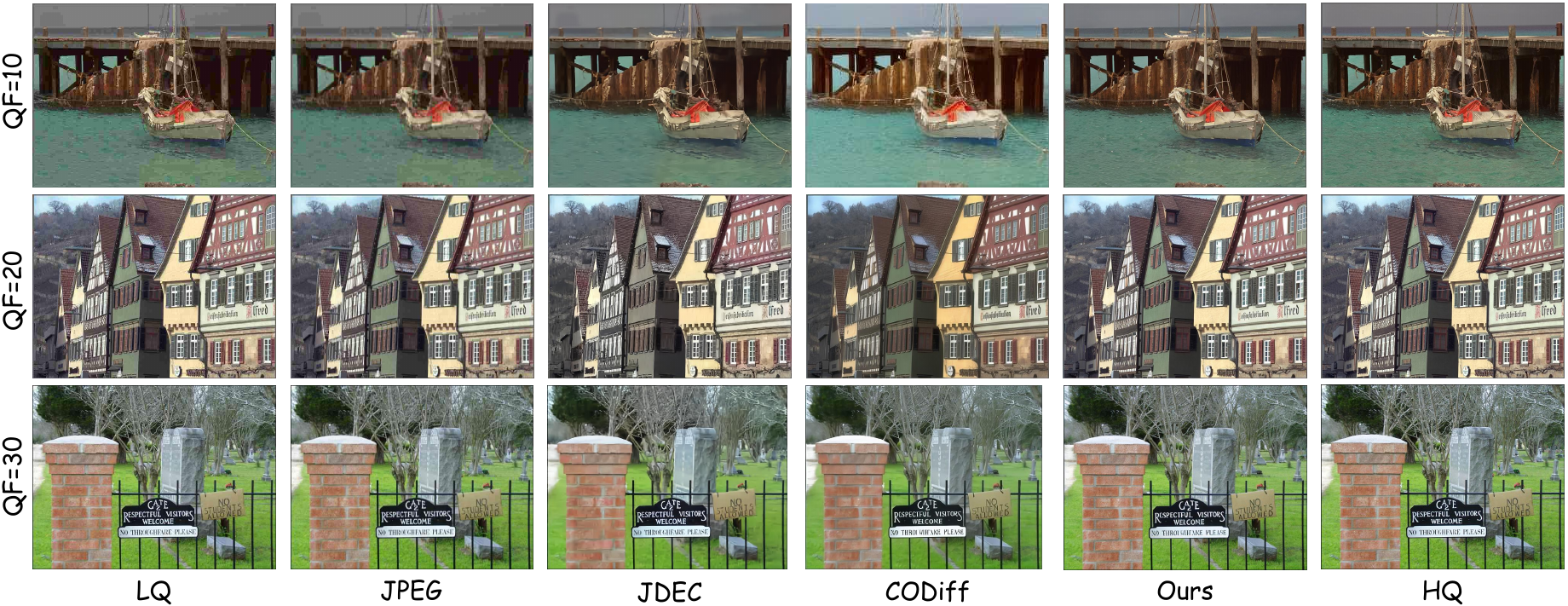}
        \vskip -0.1in 
        \caption{Qualitative results on LIVE-1 dataset.}
        \label{fig:live1}
\end{figure*}

\begin{figure*}[!t]
        \centering
        \includegraphics[width=0.96\linewidth]{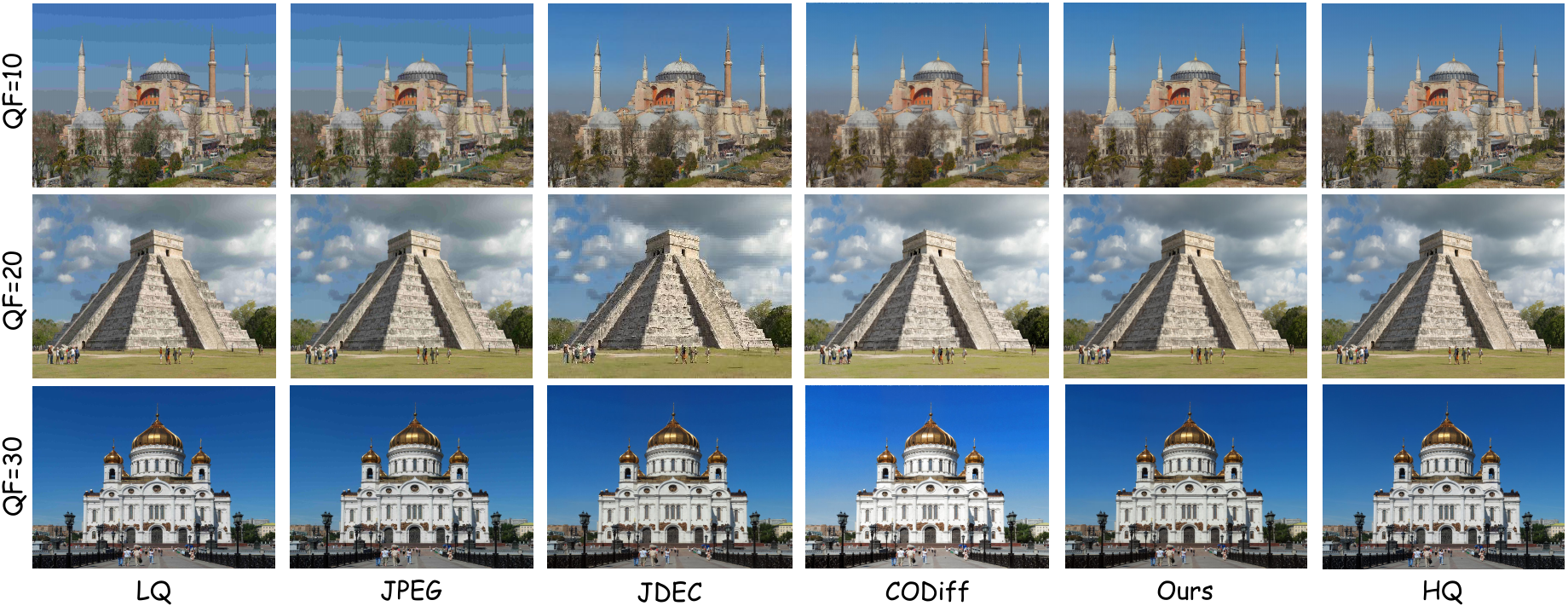}
        \vskip -0.1in 
        \caption{Qualitative results on DIV2K-val dataset.}
        \label{fig:DIV2k}
\end{figure*}

\noindent\textbf{JPEG-only restoration.}
As shown in Table~\ref{tab:live1}, DCT-SQDiff achieves the best M-IAQ across both datasets and all compression levels, while remaining competitive on LPIPS, DISTS, and MUSIQ. {These results demonstrate that the proposed DCT-aligned design effectively captures frequency-domain characteristics of JPEG compression artifacts beyond weather-specific cues}, supporting its effectiveness for generic JPEG artifact removal.

\noindent\textbf{Video H.264 compression.}
To evaluate cross-pipeline robustness, we directly apply the JPEG-trained model to H.264-compressed weather-degraded images (QP$=30/40$) without fine-tuning. As shown in Table~\ref{tab:h264}, DCT-SQDiff consistently outperforms competing methods. These results suggest that the learned frequency representations effectively transfer from JPEG to the evaluated H.264 compression settings.

\begin{table*}[t]
\scriptsize
\caption{Quantitative comparison of coupled weather degradation and H.264 compression.}
\label{tab:h264}
\vskip -0.1in
\setlength{\tabcolsep}{2pt}
\renewcommand{\arraystretch}{1.3}
\centering
\scalebox{0.87}{
\begin{tabular}{l|c|cccc|cccc|cccc|cccc|cccc}
\toprule[0.15em]

\multirow{3}{*}{Methods} & \multirow{3}{*}{QP} 
& \multicolumn{4}{c|}{OneRestore \cite{onerestore} (ECCV'24)}  
& \multicolumn{4}{c|}{CODiff-OneRes \cite{codiff,onerestore}}  
& \multicolumn{4}{c|}{HINT \cite{HINT} (ICCV'25)} 
& \multicolumn{4}{c|}{CODiff \cite{codiff} (ICCV'25)} 
& \multicolumn{4}{c}{\textbf{DCT-SQDiff} (Ours)} \\ 

& ~ 
& LPIPS$\downarrow$ & PSNR$\uparrow$ & SSIM$\uparrow$ & MUSIQ$\uparrow$
& LPIPS$\downarrow$ & PSNR$\uparrow$ & SSIM$\uparrow$ & MUSIQ$\uparrow$
& LPIPS$\downarrow$ & PSNR$\uparrow$ & SSIM$\uparrow$ & MUSIQ$\uparrow$
& LPIPS$\downarrow$ & PSNR$\uparrow$ & SSIM$\uparrow$ & MUSIQ$\uparrow$
& LPIPS$\downarrow$ & PSNR$\uparrow$ & SSIM$\uparrow$ & MUSIQ$\uparrow$ \\

\midrule[0.15em]
\multirow{2}{*}{AllWeather} & 30 
& 0.6348 & 16.456 & 0.5615 & 34.187 
& 0.6317 & 17.140 & 0.5064 & 37.677 
& \textbf{\color{myblue}{0.5105}} & \textbf{\color{myblue}{19.742}} & 0.5970 & 39.510 
& 0.6963 & 17.541 & \textbf{\color{myblue}{0.6051}} & \textbf{\color{myblue}{40.941}}
& \textbf{\color{reda}{0.3894}} & \textbf{\color{reda}{20.364}} & \textbf{\color{reda}{0.7031}} & \textbf{\color{reda}{55.317}} \\

& 40  
& 0.5345 & 17.245 & 0.6032 & \textbf{\color{myblue}{46.136}}
& 0.5694 & 18.156 & 0.6205 & 46.063
& \textbf{\color{myblue}{0.4821}} & \textbf{\color{myblue}{20.221}} & \textbf{\color{myblue}{0.6539}} & 45.456 
& 0.6841 & 18.163 & 0.6131 & 42.467
& \textbf{\color{reda}{0.3112}} & \textbf{\color{reda}{21.041}} & \textbf{\color{reda}{0.7236}} & \textbf{\color{reda}{57.164}} \\

\bottomrule[0.15em]
\end{tabular}}
\end{table*}

\begin{figure*}[!t]
        \centering
        \includegraphics[width=0.96\linewidth]{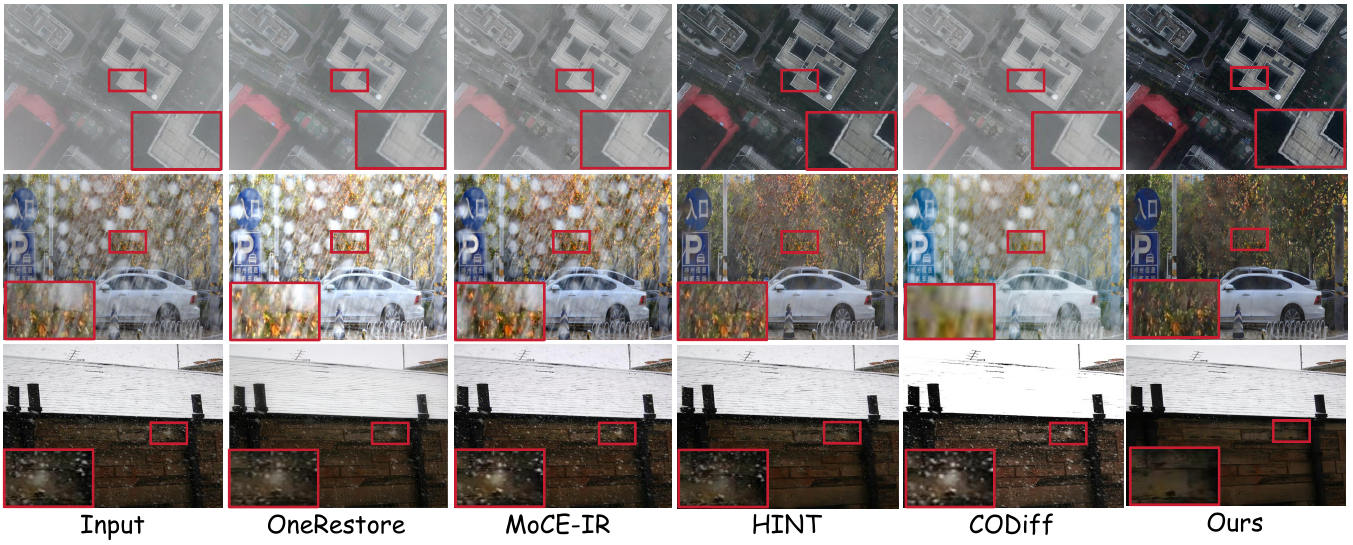}
        \vskip -0.1in 
        \caption{Visual comparison of real-world degraded images. The images were JPEG-compressed with QF=90.}
        \label{fig:real_results}
\end{figure*}

\subsection{Qualitative comparisons}

\noindent\textbf{Weather-only restoration.}
As shown in Fig.~\ref{fig:allweather_results}, existing methods exhibit limitations under different adverse weather conditions. MoCE-IR~\cite{MoCEIR} and OneRestore~\cite{onerestore} often retain weather veils and residual blur, while HINT~\cite{HINT} and PromptIR~\cite{promptir} struggle to recover fine structures and sharp boundaries. In contrast, DCT-SQDiff produces cleaner textures, sharper contours, and more natural results without noticeable halos or over-enhancement.

\noindent\textbf{Joint weather-compression restoration.}
As shown in Fig.~\ref{fig:allweather_jpeg_results}, JDEC~\cite{JDEC} and CODiff~\cite{codiff} alleviate blocking and ringing artifacts but fail to adequately remove weather degradation. Conversely, OneRestore~\cite{onerestore} and HINT~\cite{HINT} improve visibility but retain compression artifacts, particularly under severe compression (QF$=10$). The cascade CODiff-OneRes partially addresses both degradations but tends to produce over-smoothed textures and insufficient detail recovery. In contrast, DCT-SQDiff jointly suppresses compression artifacts and restores weather-degraded structures, yielding sharper details and lower residual errors, as illustrated by the zoomed-in regions and residual heatmaps.

\noindent\textbf{JPEG-only restoration.}
As shown in Figs.~\ref{fig:live1} and \ref{fig:DIV2k}, DCT-SQDiff effectively suppresses blocking and ringing artifacts across LIVE-1 and DIV2K-val at QF$=10/20/30$, while recovering finer textures than JPEG decoding, JDEC, and CODiff. Under severe compression (QF$=10$), our method better preserves high-frequency structures, particularly thin lines and text boundaries, producing results closer to the HQ reference. As compression becomes milder, all methods improve, but DCT-SQDiff maintains more consistent color fidelity and local structural details.

\noindent\textbf{Real-world degraded scenes.}
We also present qualitative comparisons on real-captured degraded scenes in Fig.~\ref{fig:real_results}. Compared with OneRestore~\cite{onerestore} and HINT~\cite{HINT}, which still retain haze residue and local blur in challenging regions, our method more effectively removes weather-induced degradation while preserving stable and natural color appearance. These results further demonstrate the practical robustness of DCT-SQDiff in real-world scenarios.

\begin{figure*}[!t]
        \centering
        \includegraphics[width=0.95\linewidth]{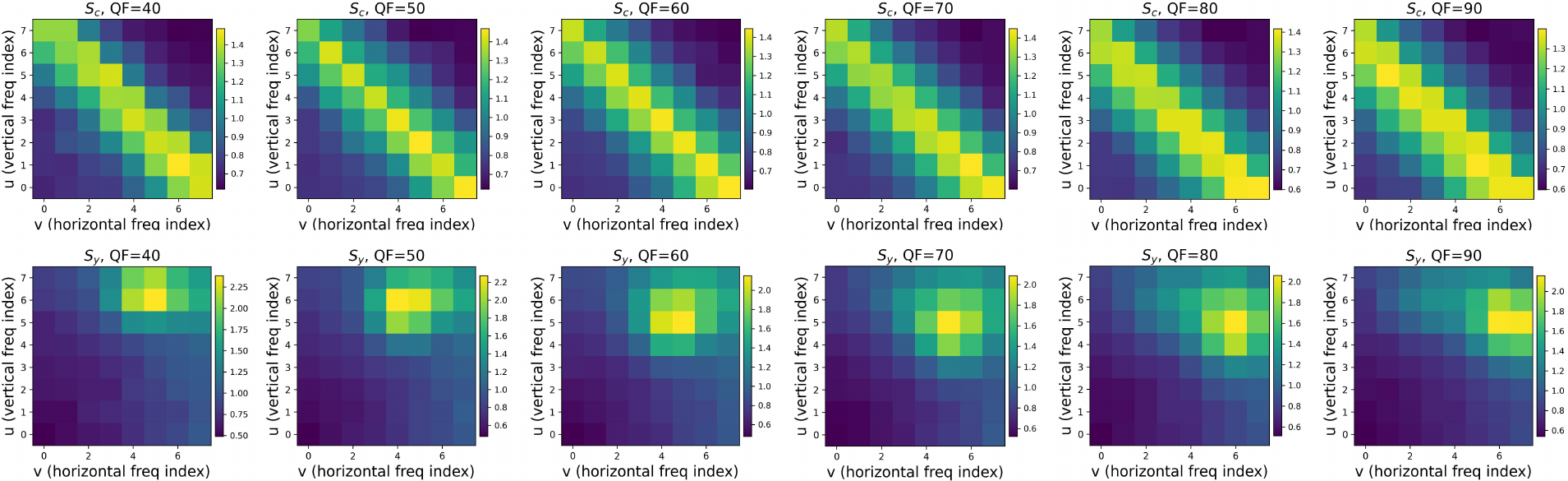}
        \vskip -0.1in 
        \caption{SQ-8 frequency compensation across QF=40,50,60,70,80,90.
  Top: $S_c$ (chroma); Bottom: $S_y$ (luma). Each panel is an $8{\times}8$ DCT-indexed map; brighter means larger gain.
  As bitrate increases (QF$\uparrow$), both maps contract smoothly.
  $S_y$ preserves a \emph{sparse} set of high-frequency hotspots rather than uniformly lifting all highs; 
  $S_c$ keeps a \emph{wider} mid–to–mid/high band while suppressing extreme high frequencies, preventing color ringing.}
        \label{fig:supp_sq8_qf_sweep}
\end{figure*}

\begin{table}[t]
\centering
\caption{Ablation on DCT-SQDiff components on AllWeather and AllWeather (QF=10/20/30).}
 \vskip -0.1in 
\setlength{\tabcolsep}{2pt}
\renewcommand{\arraystretch}{1.3}
\scalebox{0.7}{
\begin{tabular}{l|cc|cc|cc|cc}
\toprule
\multirow{2}{*}{Variant} &
\multicolumn{2}{c|}{AllWeather} &
\multicolumn{2}{c|}{(QF=10)} &
\multicolumn{2}{c|}{(QF=20)} &
\multicolumn{2}{c}{(QF=30)} \\
& PSNR$\uparrow$ & SSIM$\uparrow$
& LPIPS$\downarrow$ & MUSIQ$\uparrow$
& LPIPS$\downarrow$ & MUSIQ$\uparrow$
& LPIPS$\downarrow$ & MUSIQ$\uparrow$ \\
\midrule
Full (Ours) & \textbf{34.45} & \textbf{0.950}
& \textbf{0.331}  & \textbf{59.16}
& \textbf{0.326} & \textbf{60.79}
& \textbf{0.300}  & \textbf{62.61} \\
\midrule
w/o DCA              & 33.72 & 0.945 & 0.371 & 56.24 & 0.360 & 58.13 & 0.338 & 59.63 \\
w/o SQ\textendash8   & 34.10 & 0.948 & 0.395 & 55.83 & 0.372 & 56.27 & 0.346 & 57.90 \\
w/o CbCr branch      & 34.20 & 0.946 & 0.350 & 57.28 & 0.341 & 58.84 & 0.318 & 60.04 \\
w/o DCT\textendash spectral loss & 34.05 & 0.947 & 0.360 & 56.52 & 0.350 & 58.03 & 0.326 & 59.45 \\
w/o SQD              & 34.00 & 0.946 & 0.356 & 56.91 & 0.345 & 58.34 & 0.322 & 59.71 \\
\bottomrule
\end{tabular}
}
\label{tab:ablation_allweather}
\end{table}

\section{Ablation Studies}

\subsection{Network Components} 
We ablate the main components of our model on AllWeather under both the original images and their JPEG-compressed versions (QF=10/20/30); results are reported in Tab.~\ref{tab:ablation_allweather}. Without the DCA, PSNR drops by 2.1\% and perceptual quality under QF=10 degrades notably (LPIPS $\uparrow$ by $\sim$12\%, MUSIQ $\downarrow$ by $\sim$5\%). This indicates that feeding the denoiser explicit block-wise spectral cues is critical. Removing the proposed SQ-8 and using naive inverse-quantization leads to the largest perceptual collapse under heavy compression. At QF=10, LPIPS worsens by almost 20\% and MUSIQ drops by $\sim$6\%, while the PSNR decrease without compression is only about 1\%. This shows that SQ-8 mainly governs compression robustness via learnable per-frequency compensation. Merging Cb/Cr into the luminance stream yields only a mild PSNR drop ($<1\%$), but still causes $\sim$6\% worse LPIPS and lower MUSIQ under QF=10. In practice this appears as color bleeding and chromatic halos around highlights, confirming that luminance restoration and chroma stabilization should be decoupled. Training without the DCT-domain reconstruction loss produces $\sim$9\% worse LPIPS and $\sim$5\% lower MUSIQ at QF=10, even though the PSNR drop is just about 1\%. All components contribute in complementary ways.  The full model achieves the best balance in both fidelity and perception, especially in the low-QF regime.

\subsection{Frequency-domain modeling and block design}
To examine how DCT block choices affect performance, we compare transform size (8$\times$8 vs.\ 16$\times$16), basis type (fixed DCT vs.\ learned), frequency grouping (zigzag vs.\ none), and block alignment (aligned/overlap vs.\ random) on AllWeather and its compressed variants (QF=10/20/30), see Tab.~\ref{tab:ablation_freq_block}. The \emph{compression-aligned} 8$\times$8 DCT with zigzag grouping is consistently best. Enlarging the window to 16$\times$16 reduces PSNR by 0.35\,dB ($\approx$1\%) and, at QF=10, raises LPIPS from 0.331$\!\to\!$0.350 (+5.7\%) with a 1.06 drop in MUSIQ, indicating poorer localization of block artifacts. Replacing the fixed DCT with a learned 8$\times$8 basis also slightly hurts performance. Keeping 8$\times$8 DCT but removing zigzag degrades perception at QF=10 (LPIPS +4.2\%, MUSIQ-1.5\%), underscoring the value of structured low$\!\rightarrow\!$high grouping. Block alignment is most sensitive: random 8$\times$8 placement yields the largest drops, whereas slight overlap is largely safe (PSNR -0.12\,dB; LPIPS +1.8\%). Trends persist at QF=20/30, confirming that 8$\times$8 DCT + zigzag + aligned grid is the most stable design.

\begin{table}[t]
\centering
\caption{Ablation on frequency-domain modeling and block settings on AllWeather and AllWeather (QF=10/20/30).}
 \vskip -0.1in 
\setlength{\tabcolsep}{2pt}
\renewcommand{\arraystretch}{1.2}
\scalebox{0.7}{
\begin{tabular}{l|cc|cc|cc|cc}
\toprule
\multirow{2}{*}{(freq.\ modeling / block setting)} &
\multicolumn{2}{c|}{AllWeather} &
\multicolumn{2}{c|}{QF=10} &
\multicolumn{2}{c|}{QF=20} &
\multicolumn{2}{c}{QF=30} \\
& PSNR$\uparrow$ & SSIM$\uparrow$
& LPIPS$\downarrow$ & MUSIQ$\uparrow$
& LPIPS$\downarrow$ & MUSIQ$\uparrow$
& LPIPS$\downarrow$ & MUSIQ$\uparrow$ \\
\midrule
\textbf{8$\times$8 DCT + zigzag (Ours)} 
& \textbf{34.45} & \textbf{0.950}
& \textbf{0.331} & \textbf{59.16}
& \textbf{0.326} & \textbf{60.79}
& \textbf{0.300} & \textbf{61.61} \\
\midrule
16$\times$16 DCT 
& 34.10 & 0.947
& 0.350 & 58.10
& 0.338 & 59.72
& 0.315 & 60.68 \\
8$\times$8 learned basis
& 34.22 & 0.948
& 0.342 & 58.53
& 0.333 & 60.01
& 0.307 & 61.03 \\
8$\times$8 DCT+no zigzag
& 34.18 & 0.947
& 0.345 & 58.24
& 0.336 & 59.92
& 0.309 & 60.94 \\
8$\times$8 DCT + overlap block
& 34.33 & 0.949
& 0.337 & 58.90
& 0.330 & 60.42
& 0.304 & 61.30 \\
8$\times$8 DCT + random block
& 34.05 & 0.946
& 0.355 & 57.82
& 0.343 & 59.41
& 0.320 & 60.35 \\
\bottomrule
\end{tabular}
}
\label{tab:ablation_freq_block}
\end{table}

\begin{figure}[!t]
        \centering
        \includegraphics[width=1\linewidth]{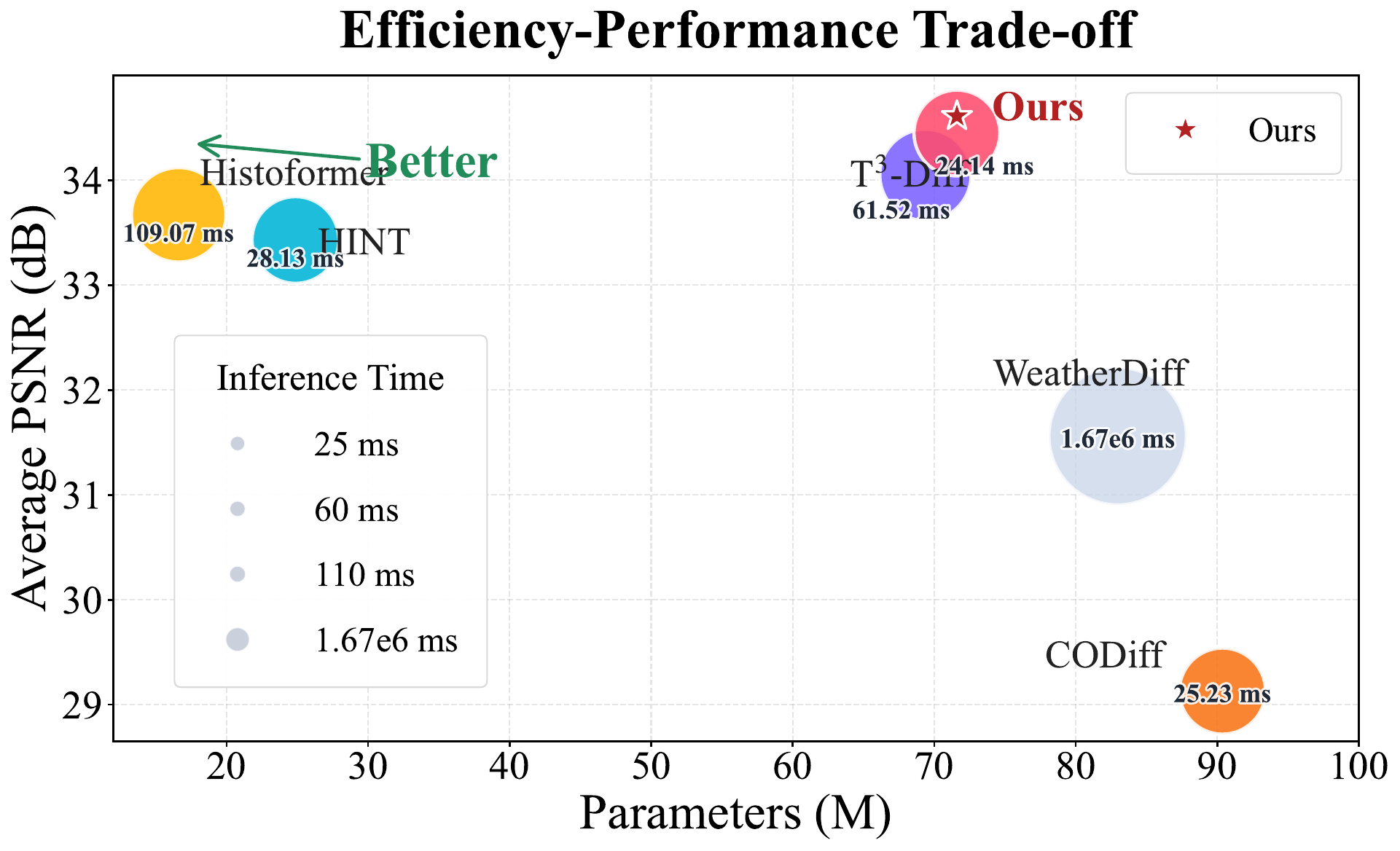}
        \vskip -0.1in 
        \caption{Efficiency-performance trade-off across methods. Bubble area scales with parameter count.}
        \label{fig:runtime_psnr_bubble}
\end{figure}

\subsection{Complexity Analysis} 
Fig.~\ref{fig:runtime_psnr_bubble} reports a comparison of parameter count, inference time, and average PSNR. Our method achieves the best average PSNR and the lowest inference latency among all compared methods, demonstrating a favorable balance between restoration quality and efficiency. Specifically, it outperforms T$^3$-Diff~\cite{t3} by +0.40 dB while reducing inference time from 61.52 ms to 24.14 ms, and it is also faster than CODiff~\cite{codiff} and HINT while producing higher PSNR.

\subsection{Discussion:SQ-8 Frequency Compensation Maps} 
We analyze how the learned SQ-8 frequency compensation adapts as compression becomes weaker. For visualization, all maps are normalized to unit mean; brighter values indicate larger multiplicative gains for the corresponding DCT modes, as shown in Fig.~\ref{fig:supp_sq8_qf_sweep}. \textbf{Chroma $S_c$.} SQ-8 learns an elevated mid-to-mid/high frequency band. As QF increases, this band becomes flatter and slightly narrower, while very high-frequency chroma modes remain relatively suppressed. This suggests that the model mainly compensates chroma blur and color bleeding in the frequency range most affected by compression, while keeping extreme chroma high frequencies conservative to avoid artificial color edges and ringing. \textbf{Luma $S_y$.} SQ-8 learns a sparse set of high-frequency luminance modes with distinctly larger gains, rather than applying uniform amplification. These localized hotspots gradually weaken as QF increases, indicating that SQ-8 identifies the luminance subbands most damaged by low bitrate and selectively enhances them instead of globally sharpening the image. As bitrate improves (QF$\uparrow$), both $S_y$ and $S_c$ smoothly shrink in intensity and spatial extent, without requiring per-QF tuning.

\begin{figure}[!t]
        \centering
        \includegraphics[width=1\linewidth]{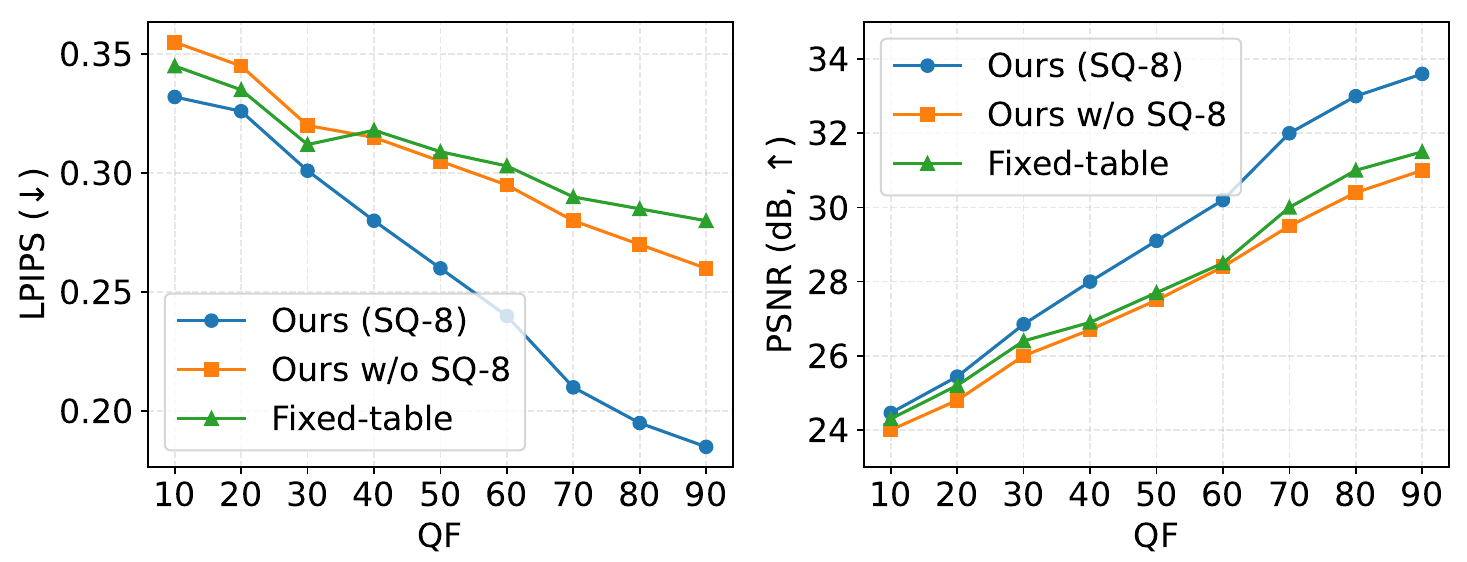}
        \caption{Bitrate generalization on AllWeather JPEG, with models trained only on QF = 10/20/30 and evaluated across QF = 10–90.}
        \label{fig:qf_generalization_curves}
\end{figure}

\subsection{Bitrate generalization from low-QF training}
In realistic deployments, compression quality often varies and may exceed the range seen during training. To examine whether our spectral design truly generalizes, we train all variants only on heavily compressed data with QF$\in\{10,20,30\}$ and evaluate on \textit{AllWeather-JPEG} for QF=10--90. We compare three settings: \textbf{(i)} DCT-SQDiff (full, with SQ-8), \textbf{(ii)} w/o SQ-8 (removing per-band gains), and \textbf{(iii)} Fixed-table (replacing SQ-8 with a handcrafted dequantization table).

As shown in Fig.~\ref{fig:qf_generalization_curves}, the full model with SQ-8 exhibits a smooth, monotonic bitrate curve: trained on low QFs, it continues to improve as QF increases and maintains PSNR in the 32--34\,dB range for QF$\geq$70, close to the uncompressed upper bound, while LPIPS steadily decreases. In contrast, removing SQ-8 yields consistently lower PSNR/LPIPS, and the fixed-table variant shows weaker gains and mild irregularities at unseen QFs, indicating sensitivity to quantization mismatch. 

\section{Conclusion}
In this work, we propose DCT-SQDiff, a single-stage diffusion framework for restoring images jointly degraded by adverse weather and lossy compression. The key idea is to operate in a compression-aligned DCT domain, where weather-induced luminance collapse and compression-induced high-frequency attenuation can be addressed separately. We introduce two core modules. The DCT Coefficient Adapter (DCA) converts block-wise DCT responses into multi-band, frequency-aware conditioning that modulates the diffusion backbone. This lets the model stabilize low-frequency luminance (removing haze/low-light veiling) while selectively recovering attenuated bands at the spatial locations. The 8$\times$8 Spectral Quantizer (SQ-8) learns strictly positive per-band gains and acts as an adaptive soft dequantizer, compensating compression-induced frequency-selective attenuation across different bitrates without relying on fixed quantization tables. On weather datasets and their JPEG variants, DCT-SQDiff achieves consistent gains in both fidelity and perceptual quality. Despite its effectiveness, DCT-SQDiff has certain limitations. First, the current evaluation mainly covers JPEG and H.264 compression, and its applicability to other compression formats remains to be explored. Second, under extremely severe compression, substantial information loss may limit the recovery of fine textures and structural details. Future work will focus on improving robustness to more diverse compression mechanisms and extreme degradation conditions.

\ifCLASSOPTIONcaptionsoff
  \newpage
\fi

\bibliographystyle{IEEEtran}
\bibliography{main}

\vspace{-40pt}

\begin{IEEEbiography}[{\includegraphics[width=1in,height=1.25in,clip,keepaspectratio]{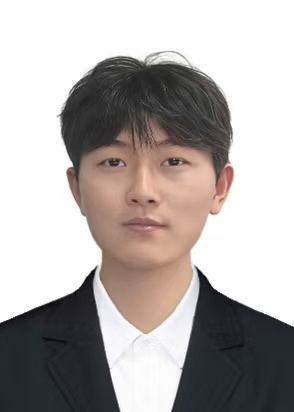}}]{Wenxuan Fang} received his master's degrees from Nanjing University of Information Science and Technology in 2024. He is currently a Ph.D. student at Nanjing University of Science and Technology. His research interests include computer vision, object detection, image dehazing, and all-in-one adverse weather image restoration.
\end{IEEEbiography}

\vspace{-50pt}
\begin{IEEEbiography}[{\includegraphics[width=1in,height=1.25in,clip,keepaspectratio]{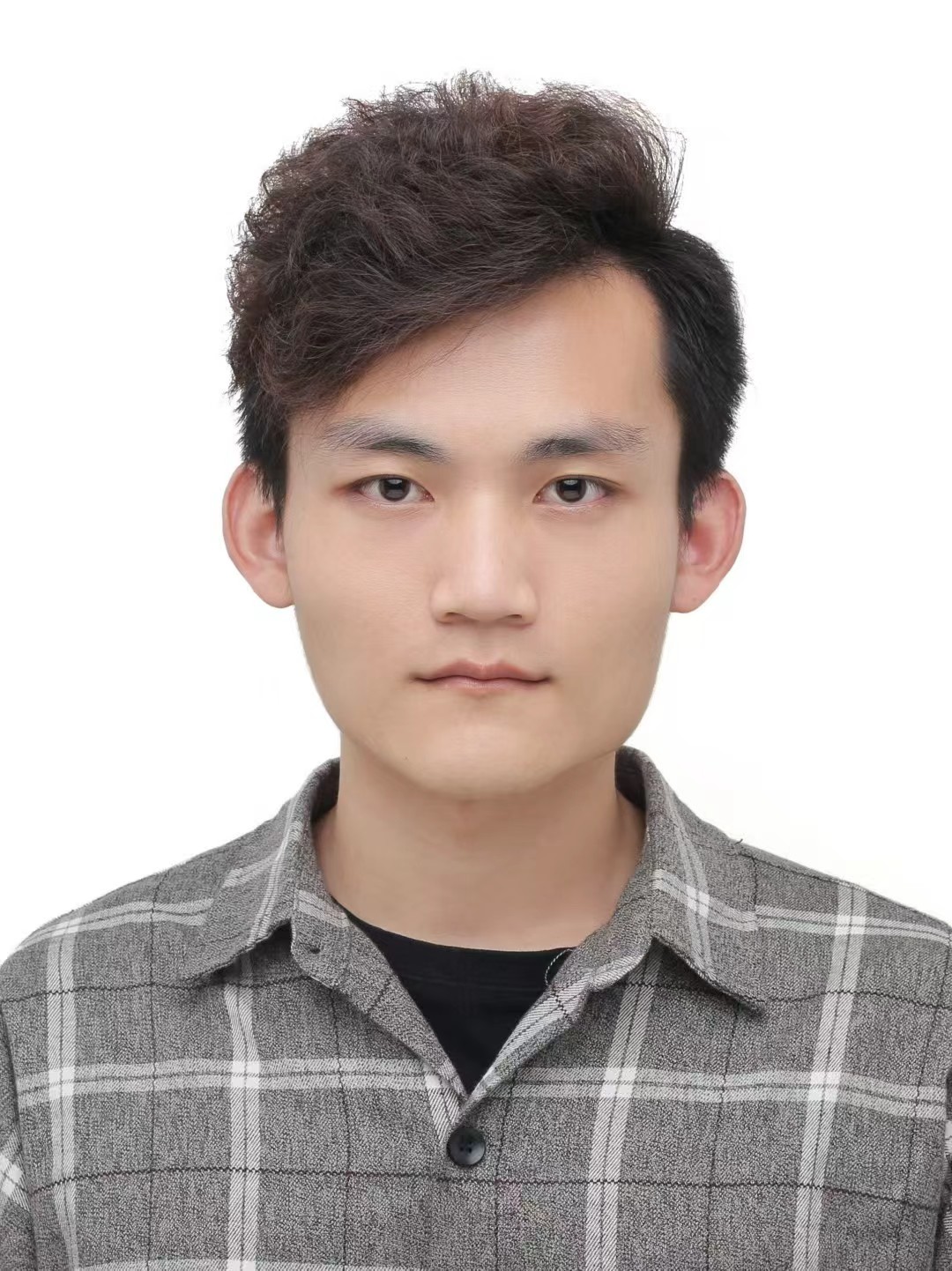}}]{Chao Wang} received the M.S. degree from Anhui University, Hefei, Anhui, China, in 2024, majoring in computer science and technology. He is currently pursuing his Ph.D. at Nanjing University of Science and Technology (NJUST), Nanjing, Jiangsu, China, under the supervision of Professor Lei Luo. His research interests focus on object detection and knowledge distillation. He has served as a reviewer for prestigious conferences such as AAAI and PRCV.
\end{IEEEbiography}

\vspace{-50pt}
\begin{IEEEbiography}[{\includegraphics[width=1in,height=1.25in,clip,keepaspectratio]{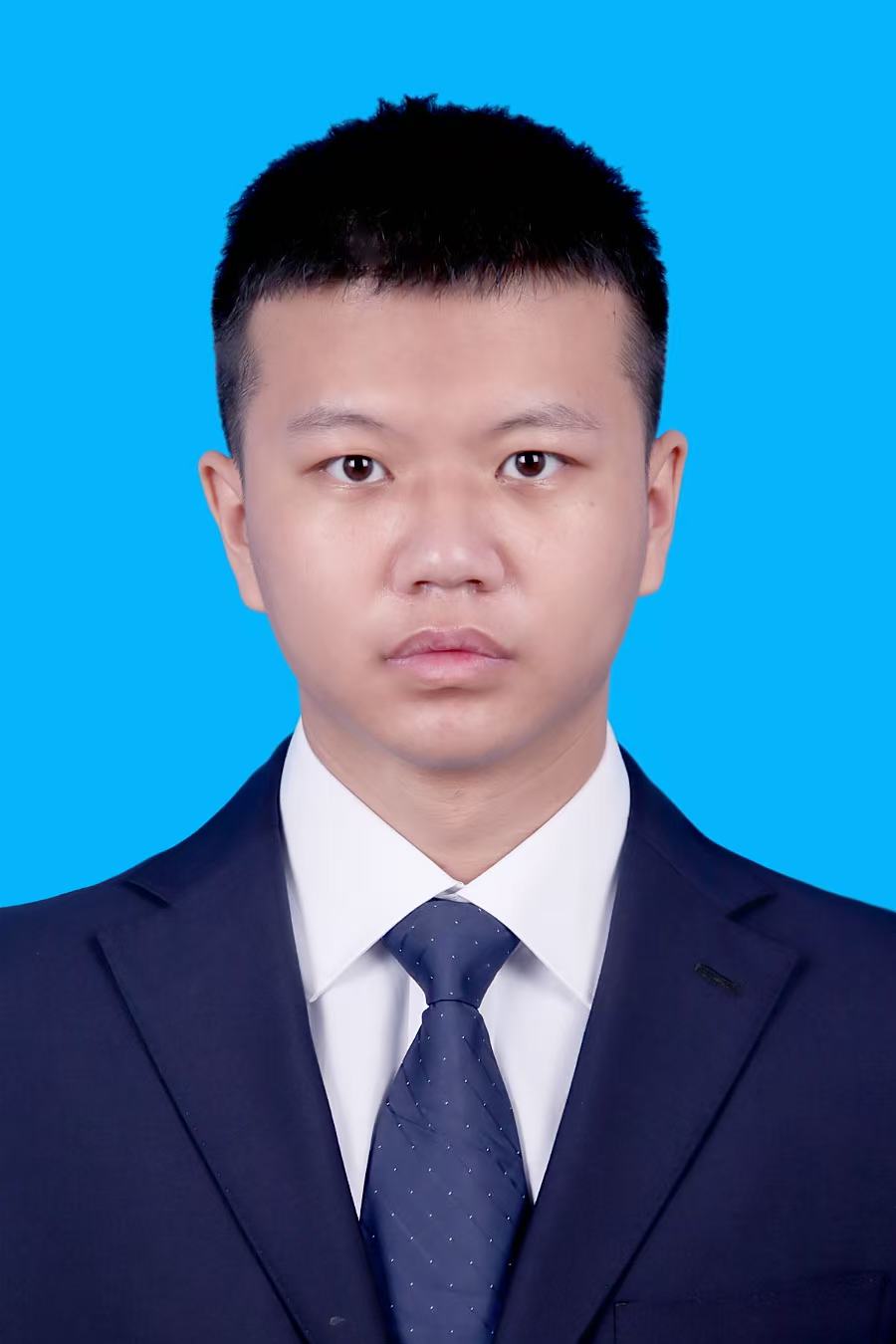}}]{Ziqi Gu} received a B.S. degree from Henan University, Kaifeng, China, in 2021 and an M.S. degree from Nanjing University of Science and Technology, Nanjing, China, in 2023. He is currently working toward a Ph.D. degree with the School of Computer Science and Engineering, Nanjing University of Science and Technology, Nanjing, China. His research interests include few-shot learning, continual learning, and image processing and analysis.
\end{IEEEbiography}

\vspace{-50pt}
\begin{IEEEbiography}[{\includegraphics[width=1in,height=1.25in,clip,keepaspectratio]{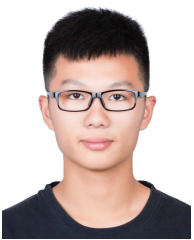}}]{Jiangwei Weng} received the M.S. degree in computer science from Huzhou University, Huzhou, China, in 2021. He is currently pursuing the Ph.D. degree in computer science and engineering with Nanjing University of Science and Technology (NJUST), Nanjing, China. His research interests include computer vision, especially on real-world image restoration and related scene reconstruction.
\end{IEEEbiography}

\vspace{-50pt}
\begin{IEEEbiography}[{\includegraphics[width=1in,height=1.25in,clip,keepaspectratio]{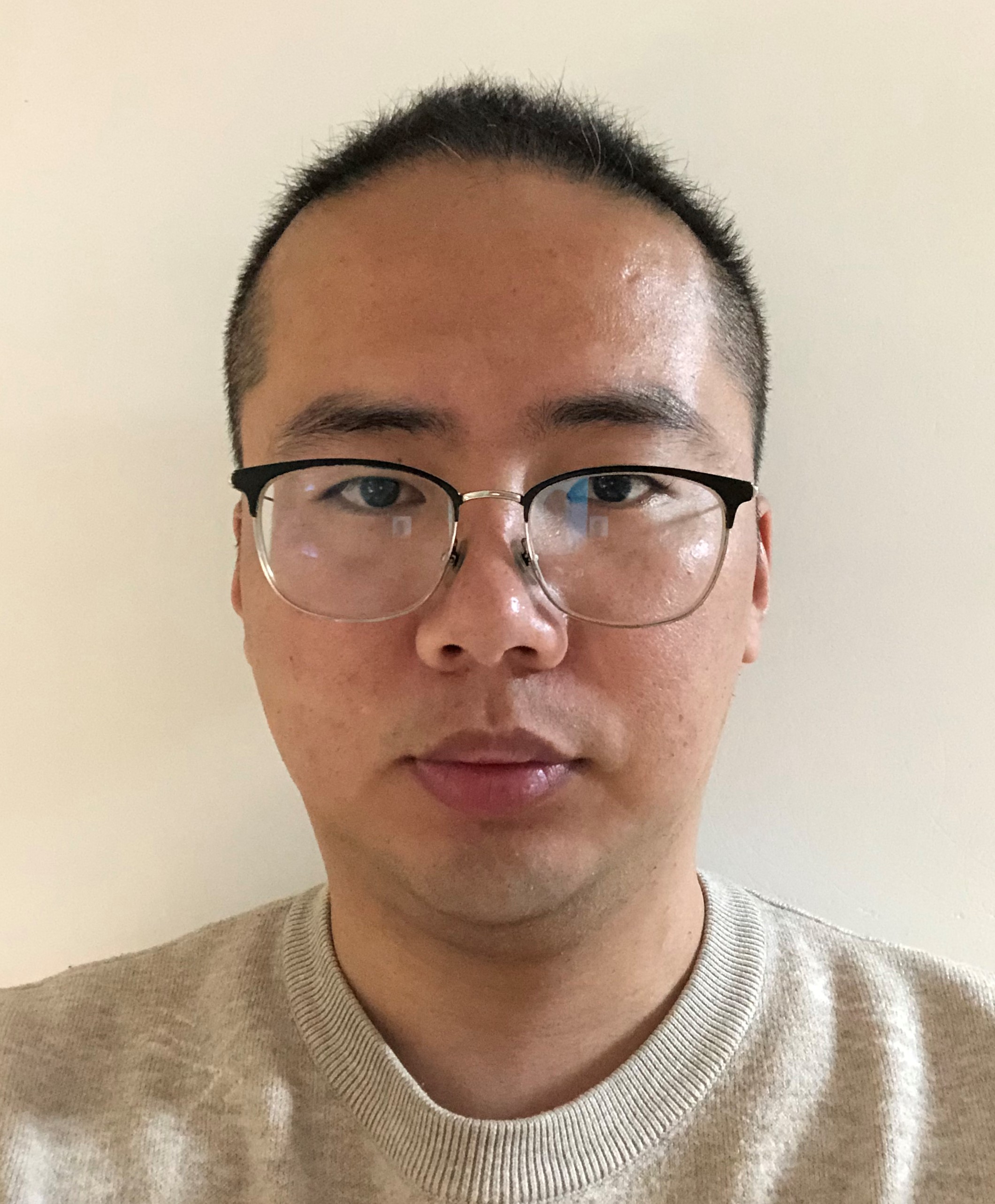}}]{Junkai Fan} received his B.E.degree in Computer Science and Technology from Fuyang Normal University, in 2015. He obtained his Ph.D. degree in Computer Science and Engineering from Nanjing University of Science and Technology. He is currently a lecturer at the School of Information Engineering, Nanjing Xiaozhuang University. His research interests include computer vision, with a focus on real-world image restoration and depth estimation. He has published several papers in top-tier conferences such as CVPR, AAAI, and NeurIPS.
\end{IEEEbiography}

\vspace{-40pt}
\begin{IEEEbiography}[{\includegraphics[width=1in,height=1.25in,clip,keepaspectratio]{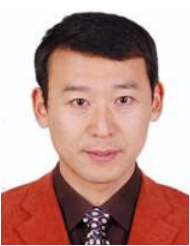}}]{Jian Yang} received the Ph.D. degree in pattern recognition and intelligence systems from Nanjing University of Science and Technology (NJUST) in 2002. From 2003 to 2007, he was a Post-Doctoral Fellow with the University of Zaragoza, Hong Kong Polytechnic University, and New Jersey Institute of Technology. Since 2007, he has been a Professor with the School of Computer Science and Technology, NJUST. His articles have been cited over 50000 times in the Scholar Google. His research interests include pattern recognition and computer vision. He is a Fellow of IAPR. He is/was an Associate Editor of Pattern Recognition, Pattern Recognition Letters, IEEE TRANSACTIONS ON NEURAL NETWORKS AND LEARNING SYSTEMS, and Neurocomputing.
\end{IEEEbiography}

\vspace{-40pt}
\begin{IEEEbiography}[{\includegraphics[width=1in,height=1.25in,clip,keepaspectratio]{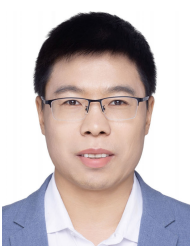}}]{Jun Li} (Member, IEEE) received the Ph.D. degree in pattern recognition and intelligence systems from Nanjing University of Science and Technology, Nanjing, China, in 2015. From October 2012 to July 2013, he was a Visiting Student with the Department of Statistics, Rutgers University, Piscataway, NJ, USA. From December 2015 to October 2018, he was a Post-Doctoral Associate with the Department of Electrical and Computer Engineering, Northeastern University, Boston, MA, USA. From November 2018 to October 2019, he was a Post-Doctoral Associate with the Institute of Medical Engineering and Science, Massachusetts Institute of Technology, Cambridge, MA, USA. He has been a Professor with the School of Computer Science and Engineering, Nanjing University of Science and Technology, since 2019. His research interests include computer vision and creative learning.
\end{IEEEbiography}

\end{document}